\documentclass[11pt]{article}

\usepackage[includeheadfoot, margin=1in]{geometry}
\usepackage[T1]{fontenc}
\usepackage{lmodern}
\usepackage{graphicx}
\usepackage{amsmath, amsfonts, amssymb, bm}
\usepackage{booktabs}
\usepackage[table]{xcolor}
\usepackage{float}
\usepackage[title]{appendix}
\usepackage[affil-it]{authblk}
\usepackage{array}
\usepackage{tabularx}
\usepackage{microtype}
\usepackage{longtable}
\usepackage{ragged2e}
\usepackage{caption}
\usepackage{enumitem}
\usepackage{placeins}
\PassOptionsToPackage{hyphens}{url}
\usepackage[colorlinks=true, linkcolor=blue!60!black, citecolor=blue!60!black, urlcolor=blue!60!black]{hyperref}

\newcommand{\email}[1]{\thanks{Email: \texttt{#1}}}

\title{\textbf{Resilience Beyond Heterogeneous Composition: Swarm-of-Swarms as a Design Pattern for Multi-Domain UAV Operations}}

\author[1]{Abhishek Phadke\email{abhishek.phadke@cnu.edu}}
\author[2]{Neelakshi Majumdar\email{neelm@uark.edu}}

\affil[1]{School of Engineering and Computing, Christopher Newport University, Newport News, VA, USA}
\affil[2]{Department of Mechanical Engineering, University of Arkansas, Fayetteville, AR, USA}

\date{}

\begin{document}

\maketitle

\begin{abstract}
Uncrewed aerial vehicle (UAV) swarm resilience requires sustaining mission coverage despite platform losses and command-and-control (C2) disruptions. Using an agent-based simulator with paired Common Random Numbers trials, we compare centralized Single Swarm control without failover (SS), with destruction-only or heartbeat-timeout failover (SS + FO, SS + HB-FO), and a federated Swarm-of-Swarms ($K$ sub-swarms) under static index assignment (SoS), spatial launch assignment (SoS-Loc), or dynamic re-clustering (SoS-Dyn). Baseline runs assume external target tracks and waypoint-only airframes; a factorial experiment relaxes both. Under fast, reliable supervisory polling, centralized failover matches SoS after an isolated leader strike. Spatial partitioning ($K > 1$) yields containment gains when repair lags behind target escape from sensor disks ($+11.2$ percentage points (pp) mean, $+40.9$~pp minimum coverage) or supervisory links degrade ($+24.1$~pp when severed). During electronic warfare jamming, static SoS beats SS + FO for southern-ingress waypoint-only fleets ($+4.7$ to $+6.1$~pp at $25\text{--}40$~km), whereas local-disk tracking, SS + HB-FO at $\le 30$~km, or dispersed deployment remove that in-jam margin (no Holm-significant static in-jam difference across $N = 20\text{--}240$, and a $-3.3$~pp post-attack deficit at $N = 240$, $74\%$ removed by SoS-Loc). SoS-Dyn beats SS + FO across scales and beats SS + HB-FO under $30\text{--}40$~km southern-ingress jamming, smaller dispersed scales ($N \le 60$), last-sensed tracks, and contested links, matching SS + HB-FO at $N = 240$ under ideal links. Relay and contention costs penalize $K = 30$ ($K^* \in [3, 15]$ under contested links), and intra-swarm vulnerability mixing mitigates multi-class failures.

\end{abstract}

\section{Introduction}
\label{sec:intro}

For two decades, the primary constraint in uncrewed aerial and multi-domain operations was platform availability: airframes had to be manufactured, and dedicated crews had to be trained to operate them. High-intensity conflict in Ukraine has shifted this operational bottleneck \cite{watling2023meatgrinder, bondar2025ukraine}. Millions of small uncrewed systems are now expended and replaced annually \cite{bondar2025ukraine, niederkofler2025components}, moving the practical limit from vehicle count to the command-and-control (C2) architecture: how many assets an operational unit can coordinate simultaneously, how rapidly formations re-allocate after losses, and how gracefully mission coverage degrades when radio links, airborne relays, or shared hardware and software components fail.

Recent defense and dual-use initiatives reflect this focus on scalable coordination. The U.S.\ Department of Defense's Replicator initiative \cite{replicator, crs2026replicator} targets rapid fielding of thousands of all-domain attritable autonomous (ADA2) systems. Complementing hardware scale, the Defense Innovation Unit (DIU) ORIENT (Opportunistic, Resilient and Innovative Expeditionary Network Topology) and ACT (Autonomous Collaborative Teaming) software awards \cite{diu2024orient}, together with the joint DIU and Defense Autonomous Warfare Group (DAWG) Autonomous Vehicle Orchestrator (AVO) Prize Challenge \cite{orchestrator}, seek resilient multi-transport networking and a vehicle-agnostic human--machine interface layer that translates commander intent into fleet-level tasking. Comparable coordination requirements arise in civil and dual-use operations, such as pairing uncrewed ground vehicle (UGV) visual observers with aerial platforms in Extended Visual Line of Sight (E-VLOS) flights \cite{phadke2026simulation}, wildfire perimeter tracking, flood surveillance, and disaster search and rescue. Across both defense and civilian settings, waypoint-tasked UAV fleets must maintain persistent sensor coverage of moving targets despite vehicle attrition, localized communication denial, and correlated component faults.

A central architectural question in such C2-dependent fleets is when supervisory leader failover suffices and when the C2 plane itself must be partitioned into smaller fault domains \cite{alberts2003power, krishnaswamy2022blastshield}. A \textbf{Single Swarm (SS)} routes all tasking through one active coordinator, enabling fleet-wide greedy matching of vehicles to targets after disturbances, but concentrating all $N$ vehicles inside a single C2 fault domain. Adding destruction-only off-board leader replacement (\textbf{SS + FO}) mitigates single-node destruction when an over-the-horizon (OTH) supervisory link promotes a standby vehicle quickly, and heartbeat-timeout promotion (\textbf{SS + HB-FO}) can also replace a jammed central leader if unjammed vehicles remain reachable. Nevertheless, centralized failover still couples the entire fleet to one active leader when supervisory repair is delayed or contested, when wide-area jamming triggers repeated leader thrashing, or when a shared controller vulnerability strikes. Conversely, a \textbf{Swarm-of-Swarms (SoS)}\footnote{Throughout this paper, \emph{SoS} abbreviates \emph{Swarm-of-Swarms} (evaluated under static index assignment \emph{SoS}, static sectors with heartbeat failover \emph{SoS + HB-FO}, spatial launch assignment \emph{SoS-Loc}, and dynamic re-clustering \emph{SoS-Dyn}), distinct from the broader systems-engineering term \emph{System-of-Systems}.} partitions the fleet into $K$ locally managed sub-swarms federated through the same OTH meta-coordinator. Partitioning confines local C2 disruptions to $1/K$ of the fleet, but introduces sector boundaries that can lag diffusing targets unless periodically re-clustered, alongside relay sensing taxes, co-channel contention, and heterogeneous fleet-layout trade-offs \cite{joshi2026classification}.

To separate leader replacement from spatial C2 partitioning quantitatively, we develop a parameterized agent-based simulator in which SS, SS + FO, SS + HB-FO, and SoS belong to a unified $K$-parameterized family, every disruption and overhead mechanism toggles independently, and paired Common Random Numbers (CRN) streams subject competing architectures to identical target motions and vehicle-ID attrition draws in every trial. Specifically, we investigate three research questions:
\begin{itemize}[leftmargin=*, itemsep=2pt, topsep=3pt]
    \item \textbf{RQ1.} Under what operational conditions does a federated Swarm-of-Swarms outperform centralized Single Swarm control, both without and with supervisory leader failover, across isolated and combined disruptions?
    \item \textbf{RQ2.} How does sub-swarm count $K$ affect mission coverage across communication windows when airborne relay, shared-spectrum contention, fleet-to-target density, and contested OTH supervisory constraints interact?
    \item \textbf{RQ3.} How should heterogeneous platforms with shared hardware or software vulnerabilities be distributed across C2 sub-swarm boundaries to mitigate randomized common-mode failures?
\end{itemize}

This study makes five contributions. First, it separates spatial C2 partitioning from supervisory leader failover (both destruction-only and heartbeat-timeout, across two promotion rules) within a strictly synchronized CRN framework, delineating the tested launch, fleet-scale, and onboard-autonomy regimes under which partitioning outperforms centralized failover (\S\ref{sec:model}, \S\ref{sec:core_results}, \S\ref{sec:exp10}). Second, it estimates a kinematic coordinator-replacement timescale criterion from sensor radius and target speed, verifying dimensionless cliff-onset collapse across four $(R, v_{\mathrm{target}})$ settings and 1-step blackout increments while characterizing how post-cliff trough depth increases with sensor radius $R$ (\S\ref{sec:timescale_theory}, \S\ref{sec:exp6}). Third, it separates target random-walk diffusion (driving post-jamming recovery lag after southern ingress) from initial index-assignment mismatch in large dispersed theaters, showing how nearest-sector initialization (SoS-Loc) and periodic spatial re-clustering (SoS-Dyn) address each (\S\ref{sec:exp2}, \S\ref{sec:exp8}, \S\ref{sec:exp9}). Fourth, it characterizes how relay sensing taxes, co-channel contention, jammer geometry, sensor surplus $N/M$, and OTH link reliability jointly shape sub-swarm granularity (\S\ref{sec:exp3}, \S\ref{sec:exp7}). Fifth, it quantifies intra-swarm versus sector-aligned vulnerability diversity under randomized multi-class exploits (\S\ref{sec:exp4}, \S\ref{sec:exp9}).

\section{Related Work}
\label{sec:related}

\paragraph{Multi-agent organizational paradigms, C2 agility, and fault-domain slicing.}
Multi-agent coordination architectures span a continuum from centralized tasking to fully distributed control \cite{horling2004survey, chung2018survey}. In command-and-control theory, Alberts and Hayes \cite{alberts2003power} argue for modular, edge-empowered C2 organizations that sustain local responsiveness when higher-echelon links degrade. Within robotics, Horling and Lesser \cite{horling2004survey} distinguish rigid hierarchies from holonic or federated organizations in which semi-autonomous sub-teams operate under replaceable local coordinators, as demonstrated in industrial reconfiguration by Vrba and Ma{\v{r}}{\'i}k \cite{vrba2010}. Systems studies highlight the trade-offs along this spectrum: Hu et~al.\ \cite{hu2018centralize} report higher assignment quality under centralized swarm coordination alongside scalability limits driven by tail-at-scale latency effects, while Varadharajan et~al.\ \cite{varadharajan2024hierarchies} show that hierarchical robot swarms scale to larger, more complex environments than egalitarian designs. An analogous architectural principle holds in cloud networking: Krishnaswamy et~al.\ \cite{krishnaswamy2022blastshield} demonstrate in \textit{BlastShield} that slicing Microsoft's production wide-area network into independent fault-domain controllers reduces traffic loss from controller failures by $60\%$ while retaining near-centralized throughput. On the adversarial control side, Wang et~al.\ \cite{s23062904} survey resilient consensus under denial-of-service, spoofing, and Byzantine faults, and Gong et~al.\ \cite{gong2024tcyb} develop a twin-layer formation-tracking protocol separating edge-level link attacks from node-level cyber-physical attacks, motivating our two-tier C2 abstraction.

\paragraph{UAV swarm resilience, topological failure, and design diversity.}
Phadke and Medrano \cite{phadke2022towards} categorize UAV swarm resiliency mechanisms across communication, positioning, and fault-recovery layers, noting that single-threat evaluations obscure cross-threat trade-offs documented in application-specific deployments \cite{phadke2023examining}. Phadke et~al.\ \cite{phadke2023simulator} outline factorial simulator design practices that inform our composable disruption toggles. Extending resilience analysis to fleet composition, Joshi et~al.\ \cite{joshi2026classification} classify swarm heterogeneity across functional behavior, hardware/sensing structure, and operational domain, while leaving open how vulnerability classes should map onto C2 group boundaries. In dependable computing, mitigating common-cause failures through intentional diversity dates to $N$-version programming by Avi{\v{z}}ienis \cite{avizienis1985nversion} and diverse software systems by Forrest et~al.\ \cite{forrest1997building}. Our experiments E4 and E9a quantify this design-diversity principle across C2 sub-swarm boundaries while discussing multi-protocol coordinator and logistics costs. Complementing compositional studies, Hu et~al.\ \cite{HU2025110608} apply percolation theory to distance-weighted preferential-attachment UAV graphs under random and betweenness-targeted node removals, and Zhang and Liu \cite{zhang2024network} evaluate a double-layer coupled UAV swarm network model across clustered, random, and scale-free topologies. Whereas \cite{HU2025110608, zhang2024network} evaluate graph connectivity, our framework measures closed-loop mobile-target coverage and recovery.

\paragraph{Multi-robot task allocation (MRTA) and communication-denied swarming.}
In the MRTA taxonomy of Gerkey and Matari{\'c} \cite{gerkey2004formal}, our baseline tracking task corresponds to single-task robots, single-robot primary coverage with redundant escorts, and instantaneous assignment (ST-SR-IA) re-solved at each step. Decentralized auction protocols such as the Consensus-Based Bundle Algorithm (CBBA) of Choi et~al.\ \cite{choi2009cbba} offer a coordinator-free baseline via peer consensus, trading leader vulnerability for multi-hop convergence bandwidth. For adversarial or long-endurance tracking, Zhou et~al.\ \cite{zhou2019resilient} establish submodular guarantees against worst-case sensor removals, Ma et~al.\ \cite{ma2023target} apply deep reinforcement learning to maneuvering-target tracking, Notomista et~al.\ \cite{notomista2022resilient} formulate survivability- and energy-aware heterogeneous task allocation, and Calvo and Capit{\'a}n \cite{calvo2024heterogeneous} model long-endurance heterogeneous MRTA with battery constraints and online replanning, and Xiang et~al.\ \cite{xiang2024dynamic} jointly optimize dynamic sub-swarm clustering, path planning, and transmit power for multi-target tracking under malicious jamming. Under severe electronic warfare (EW) and Global Navigation Satellite System (GNSS) denial, Horyna et~al.\ \cite{10508712} demonstrate communication-free local swarming via onboard visual bearing, and Phadke \cite{phadke2026simulation} evaluates vision-based UGV tracking of UAVs without telemetry links, directly motivating our Experiment~10 local sensor-disk tracking sensitivity test.

\paragraph{Operational and programmatic context.}
Field and acquisition reports underscore why C2 organization and component diversity must be analyzed together. Following the August~2023 announcement of Replicator \cite{replicator}, DIU's November~2024 ORIENT and ACT awards \cite{diu2024orient} and January~2026 DIU/DAWG AVO solicitation \cite{orchestrator} target resilient multi-transport networking and vehicle-agnostic fleet tasking across heterogeneous formations, while Congressional Research Service analysis by Sayler \cite{crs2026replicator} outlines congressional oversight questions regarding program funding, technical, schedule, and cost risk, system effectiveness, and force structure for ADA2 fielding. Allied flight programs, including the UK Defence Science and Technology Laboratory's \textit{Many Drones Make Light Work} Phase~3 trials of up to 20 drones, reported in January~2021 \cite{dstl2021mmds}, and the April~2023 trilateral AUKUS AI and autonomy trial \cite{aukus2023trial}, likewise test multi-vendor collaborative tasking. Frontline assessments from Ukraine \cite{watling2023meatgrinder, bondar2025ukraine, niederkofler2025components} illustrate these pressures at scale: Watling and Reynolds \cite{watling2023meatgrinder} document ubiquitous tactical EW and rapid platform attrition; Ukraine initiated a dedicated Unmanned Systems Forces branch in February~2024 and enacted its establishment in June~2024 (Presidential Decrees No.~51/2024 and No.~382/2024 \cite{ukraine_decrees2024, bondar2025ukraine}) to coordinate cross-sector operations; and Bondar \cite{bondar2025ukraine} and Niederkofler \cite{niederkofler2025components} report annual usage growing from roughly 3{,}000--5{,}000 UAVs in 2022 to 2.0--2.2~million in 2024 (with $96.2\%$ of UAVs used in 2024 produced domestically \cite{bondar2025ukraine} and 2025 targets reaching 4.5~million \cite{niederkofler2025components}), while noting systemic exposure to shared imported chipsets and radio modules.

Prior simulation studies rarely compare federated C2 partitioning against centralized control equipped with identical destruction and heartbeat-timeout failover, nor do they jointly test kinematic blackout thresholds, relay and spectrum overhead, dynamic re-clustering across fleet scales, randomized multi-class exploits, and onboard tracking relaxations in one controlled testbed.

\section{Formal Model, Kinematic Criterion, and Methodology}
\label{sec:model}

Table~\ref{tab:notation} lists all mathematical symbols used in the model and experiments. All discrete entity and group indices are 0-based.

\begin{table}[t!]
    \centering\small
    \setlength{\tabcolsep}{5pt}
    \renewcommand{\arraystretch}{1.07}
    \caption{Summary of mathematical notation and model symbols.}
    \label{tab:notation}
    \begin{tabularx}{0.92\textwidth}{@{}>{\RaggedRight\arraybackslash}p{1.65in} >{\RaggedRight\arraybackslash}X@{}}
        \toprule
        \textbf{Symbol} & \textbf{Definition} \\
        \midrule
        $\Omega = [0, A]^2$ & Planar square operational arena of side length $A$ \\
        $N,\; M,\; R$ & Fleet size ($i \in \{0,\dots,N-1\}$), target count ($j \in \{0,\dots,M-1\}$), and sensor radius \\
        $T_{\max},\; t$ & Simulation horizon and discrete timestep index ($t \in \{0, \dots, T_{\max}-1\}$) \\
        $\mathbf{p}_i(t),\; \mathbf{w}_i(t),\; a_i(t)$ & Position, commanded waypoint, and survival indicator ($1 =$ alive, $0 =$ lost) of UAV $i$ \\
        $\mathbf{q}_j(t),\; \hat{\mathbf{q}}_j(t),\; \theta_j(t),\; \sigma_\theta$ & True position, coordinator-known position, heading, and heading jitter bound of target $j$ \\
        $v_{\mathrm{drone}},\; v_{\mathrm{target}},\; \rho$ & UAV speed, target speed, and mean directional persistence $\sin(\sigma_\theta)/\sigma_\theta$ \\
        $\mathcal{A}(t),\; \mathcal{S}(t),\; \mathbb{I}(\cdot)$ & Surviving UAV set, active ground-sensing UAV set, and binary indicator function \\
        $C(t),\; \bar{C}_{[t_a, t_b)}$ & Instantaneous target coverage fraction and time-averaged coverage on $[t_a, t_b)$ \\
        $K$ & Number of C2 sub-swarms ($k \in \{0,\dots,K-1\}$; $K = 1$ is Single Swarm) \\
        $\sigma_i(t),\; c_k(t),\; \mathcal{T}_k(t)$ & Sub-swarm index of UAV $i$, local coordinator of sub-swarm $k$, and target subset of $k$ \\
        $\mathcal{D}_k^{\mathrm{link}}(t),\; \mathcal{C}_k(t),\; \mathcal{D}_{\mathrm{rem}}$ & Alive unjammed sensor members of $k$, failover candidate pool of $k$, and unassigned subset \\
        $n_k(t),\; n_{\min},\; n_{\mathrm{donor}},\; d^*$ & Surviving count in sub-swarm $k$, rebalance trigger, minimum donor size, and donor index \\
        $\tau_{\mathrm{meta}},\; L,\; \tau_{\mathrm{escape}},\; \Pi_{\mathrm{meta}}$ & Meta-poll period, realized blackout duration, escape time $(R-v_{\mathrm{target}})/v_{\mathrm{target}}$, and $L/\tau_{\mathrm{escape}}$ \\
        $t_{\mathrm{attrit}},\; p_{\mathrm{attrit}}$ & Attrition onset timestep and per-step independent vehicle attrition probability \\
        $t_{\mathrm{decap}},\; m$ & Coordinator strike timestep and count of simultaneously struck coordinators ($m \in \{0,\dots,K\}$) \\
        $t_{\mathrm{jam}},\; \Delta t_{\mathrm{jam}},\; r_{\mathrm{jam}},\; \mathbf{c}_{\mathrm{jam}}$ & Jamming onset, duration, circular denial radius, and jammer center coordinate \\
        $V,\; v_i,\; t_{\mathrm{exploit}},\; c$ & Vulnerability class count, class of UAV $i$ ($\{0,\dots,V-1\}$), exploit time, and failed class count ($\{0,\dots,V\}$) \\
        $\alpha,\; p_{\mathrm{tx}}(K),\; p_{\mathrm{meta}}$ & Spectrum contention rate, local sub-coordinator delivery probability, and OTH poll reception probability \\
        \bottomrule
    \end{tabularx}
\end{table}

\subsection{Operational Arena, Kinematics, and Baseline C2-Isolating Assumptions}
\label{sec:mission_model}

We model $N$ homogeneous-kinematics UAVs tasked with maintaining sensor coverage over $M$ mobile ground targets inside a square arena $\Omega = [0, A]^2$ across discrete steps $t \in \{0, 1, \dots, T_{\max} - 1\}$. Adopting a nominal physical step duration of $1$~min maps the baseline speeds ($v_{\mathrm{drone}} = 2.0$~km/step, $v_{\mathrm{target}} = 0.7$~km/step) to $120$~km/h medium-endurance UAVs tracking $42$~km/h surface vehicles over a $200$-min mission across a $100 \times 100$~km theater. The baseline sensor radius $R = 10.0$~km represents a medium-altitude electro-optical/infrared or synthetic-aperture surveillance footprint; smaller low-altitude footprints compress the target escape timescale proportionally, as tested across multiple $(R, v_{\mathrm{target}})$ pairs in \S\ref{sec:exp6}.

Target $j \in \{0, \dots, M - 1\}$ initializes uniformly in $\Omega$ with heading $\theta_j(0) \sim \mathcal{U}(0, 2\pi)$ and executes a correlated random walk with per-step turn $\Delta\theta_j(t) \sim \mathcal{U}(-\sigma_\theta, +\sigma_\theta)$:
\begin{equation}
    \theta_j(t + 1) = \theta_j(t) + \Delta\theta_j(t), \qquad
    \tilde{\mathbf{q}}_j(t + 1) = \mathbf{q}_j(t) + v_{\mathrm{target}}
    \begin{bmatrix} \cos\theta_j(t + 1) \\ \sin\theta_j(t + 1) \end{bmatrix},
    \label{eq:target_walk}
\end{equation}
with specular velocity reflection and clamping at $\partial\Omega$. In Experiments E1--E8, E9a, and E10, UAVs $i \in \{0, \dots, N - 1\}$ launch along a southern ingress strip ($x_i(0)$ evenly spaced on $[2, A - 2]$, $y_i(0) \sim \mathcal{U}(0, 5)$~km) with survival state $a_i(0) = 1$; in the constant-density fleet-scaling sweep (E9b), vehicles initialize dispersed uniformly across $[2, A - 2]^2$ so pre-disruption convergence does not depend on arena side $A$. Each step executes in fixed causal order: targets move first, supervisory polls and mid-step disruptions resolve next, active unjammed coordinators assign waypoints, and surviving UAVs advance toward their commanded waypoint $\mathbf{w}_i(t) \in \Omega$ at speed up to $v_{\mathrm{drone}}$:
\begin{equation}
    \mathbf{p}_i(t + 1) = \mathbf{p}_i(t) + \min\!\Big(v_{\mathrm{drone}},\, \|\mathbf{w}_i(t) - \mathbf{p}_i(t)\|_2\Big)\,
    \frac{\mathbf{w}_i(t) - \mathbf{p}_i(t)}{\|\mathbf{w}_i(t) - \mathbf{p}_i(t)\|_2},
    \label{eq:drone_kinematics}
\end{equation}
holding station ($\mathbf{p}_i(t + 1) = \mathbf{p}_i(t)$) when $\|\mathbf{w}_i(t) - \mathbf{p}_i(t)\|_2 = 0$.

Two isolating assumptions govern baseline runs (E1--E9) and are relaxed factorially in Experiment~10 (\S\ref{sec:exp10}): (i)~\emph{external target-track feed}, whereby active coordinators assign vehicles using current target positions $\hat{\mathbf{q}}_j(t) = \mathbf{q}_j(t)$ (representing standoff radar, satellite, acoustic, or other intelligence, surveillance, and reconnaissance (ISR) cueing external to the local swarm), rather than stale last-sensed coordinates; and (ii)~\emph{waypoint-only, C2-dependent airframes}, whereby a vehicle without fresh C2 updates holds its last commanded waypoint $\mathbf{w}_i(t)$ rather than autonomously pursuing targets inside its own sensor disk.

Let $\mathcal{A}(t) = \{i \in \{0,\dots,N-1\} : a_i(t) = 1\}$ be the surviving fleet and $\mathcal{S}(t) \subseteq \mathcal{A}(t)$ the active ground-sensing platforms. Target $j$ is covered at step $t$ if at least one active sensor lies strictly within distance $R$:
\begin{equation}
    C(t) = \frac{1}{M} \sum_{j=0}^{M-1} \mathbb{I}\!\left(\min_{i \in \mathcal{S}(t)} \|\mathbf{p}_i(t) - \mathbf{q}_j(t)\|_2 < R\right),
    \qquad
    \bar{C}_{[t_a, t_b)} = \frac{1}{t_b - t_a} \sum_{t = t_a}^{t_b - 1} C(t).
    \label{eq:coverage}
\end{equation}

\subsection{\texorpdfstring{$K$}{K}-Parameterized C2 Architectures, Failover Triggers, and Promotion Rules}
\label{sec:arch_family}

\begin{figure}[t!]
    \centering
    \includegraphics[width=0.98\textwidth]{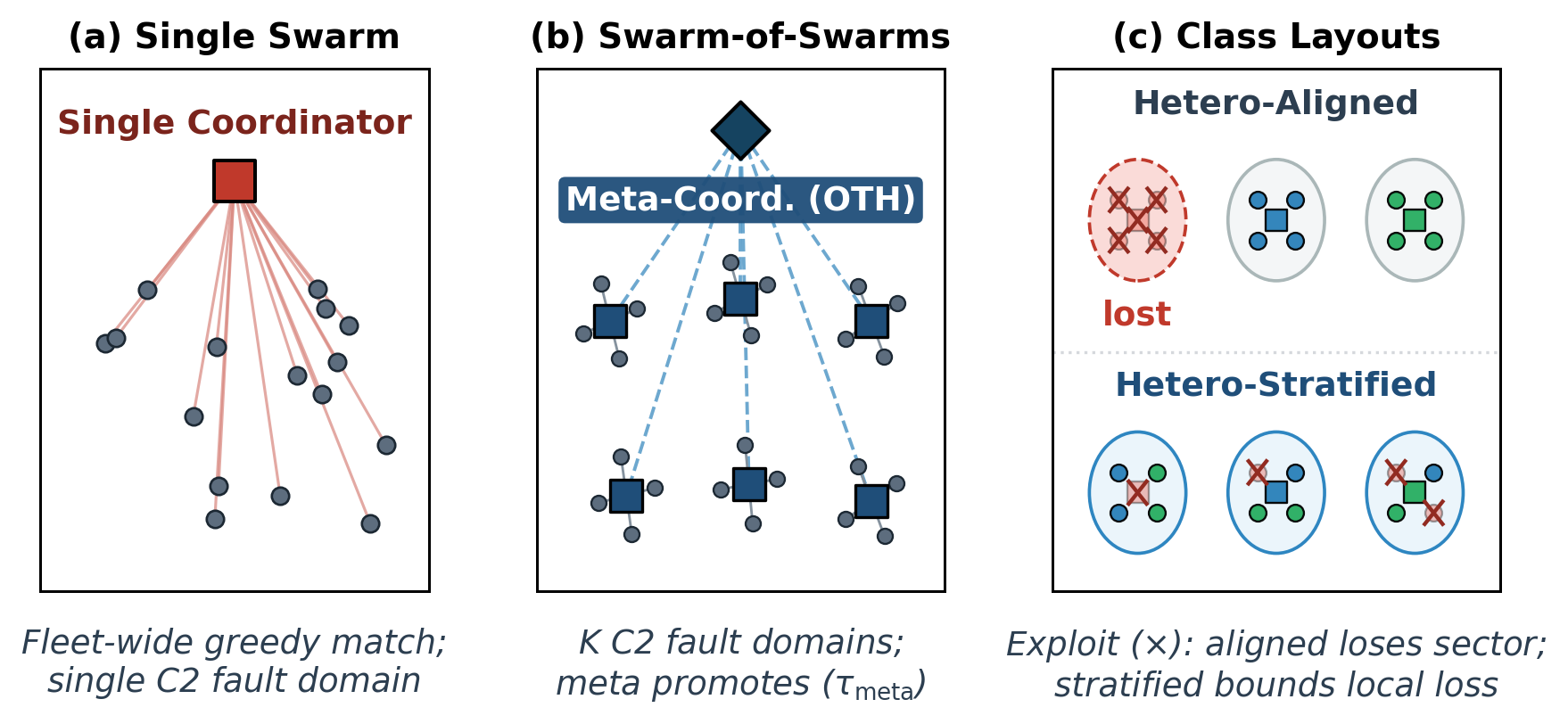}
    \caption{Architectural and compositional comparison. (a)~\textbf{Single Swarm ($K = 1$)} routes all waypoint tasking through one active coordinator using fleet-wide greedy matching within a single C2 fault domain (evaluated without failover, with destruction-only failover, and with heartbeat-timeout failover). (b)~\textbf{Swarm-of-Swarms ($K > 1$)} partitions the fleet into $K$ C2 fault domains under local sub-coordinators federated via an OTH meta-coordinator polling at period $\tau_{\mathrm{meta}}$. (c)~\textbf{Heterogeneity layouts ($V$ classes)}: \textbf{Hetero-Aligned} loses an entire sector to a class-0 exploit ($\times$), whereas \textbf{Hetero-Stratified} bounds local losses per sub-swarm.}
    \label{fig:arch}
\end{figure}

Figure~\ref{fig:arch} illustrates the unified $K$-parameterized family ($K \in \{1, \dots, M\}$), within which failover trigger, promotion rule, and spatial partitioning are orthogonal controls:
\begin{itemize}[leftmargin=*, itemsep=2pt, topsep=2pt]
    \item \textbf{SS (no failover, $K = 1$):} All vehicles and targets share one partition ($\sigma_i(t) \equiv 0$, $\mathcal{T}_0 = \{0,\dots,M-1\}$) under coordinator $c_0(0) = 0$ without leader replacement.
    \item \textbf{SS + FO (destruction-only failover, $K = 1$):} Identical single-partition greedy assignment, except the OTH meta-coordinator polls every $\tau_{\mathrm{meta}}$ steps (subject to reception probability $p_{\mathrm{meta}}$) and promotes a surviving vehicle whenever $c_0$ has been destroyed.
    \item \textbf{SS + HB-FO (heartbeat-timeout failover, $K = 1$):} Extends supervisory failover so that if a live coordinator is silenced inside an active jam disk across a scheduled supervisory poll (missing heartbeats for up to $\tau_{\mathrm{meta}}$ steps), the meta-coordinator promotes a reachable (unjammed) surviving vehicle, and the silenced leader stands down to a normal sensor member upon reconnecting (tested in E2, E5, E8, E9b, and E10).
    \item \textbf{SoS, SoS + HB-FO, SoS-Loc, and SoS-Dyn ($K > 1$, federated with failover):} At $t = 0$, targets are partitioned into $K$ spatial sectors $\{\mathcal{T}_0, \dots, \mathcal{T}_{K-1}\}$ via $25$-iteration $k$-means clustering on $\{\mathbf{q}_j(0)\}$. In default static \textbf{SoS} (destruction-only failover), vehicles join sub-swarms by index via $\sigma_i(0) = i \bmod K$ ($N/K$ vehicles per sub-swarm, while $k$-means target counts $|\mathcal{T}_k|$ vary across clusters) with initial sub-coordinators $c_k(0) = k$; \textbf{SoS + HB-FO} adds heartbeat-timeout leader replacement within those fixed sectors as a diagnostic ablation in E5 and E8; and under dispersed deployment (E9b), \textbf{SoS-Loc} assigns $N/K$ nearest vehicles at $t = 0$ round-robin to each sector centroid and selects the member nearest each centroid as $c_k(0)$.
\end{itemize}

\paragraph{Two-pass greedy waypoint matching and supervisory repair.}
At each step $t$, every alive, unjammed coordinator $c_k(t)$ updates waypoints for its alive, unjammed sensor members $\mathcal{D}_k^{\mathrm{link}}(t)$ over $\mathcal{T}_k(t)$ via two-pass greedy matching: (1)~iterating $j \in \mathcal{T}_k(t)$, each target claims its nearest unassigned vehicle $i^* = \arg\min_{i \in \mathcal{D}_{\mathrm{rem}}} \|\mathbf{p}_i(t) - \hat{\mathbf{q}}_j(t)\|_2$, setting $\mathbf{w}_{i^*}(t) = \hat{\mathbf{q}}_j(t)$; and (2)~remaining vehicles in $\mathcal{D}_{\mathrm{rem}}$ escort their nearest target in $\mathcal{T}_k(t)$.

Supervisory OTH polls execute immediately after target motion and prior to step-$t$ disruptions ($t \in \{\tau_{\mathrm{meta}}, 2\tau_{\mathrm{meta}}, \dots\}$, or exact post-strike steps $t - t_{\mathrm{decap}} \in \{L, 2L, \dots\}$ in E6), succeeding with probability $p_{\mathrm{meta}} \in [0, 1]$. In \emph{default static-partition repair} (SoS and SoS-Loc), target subsets $\mathcal{T}_k$ remain fixed after $t = 0$; when $K > 1$, any depleted sub-swarm with $n_k(t) < n_{\min} = \max(1, \lfloor 0.60\,N/K \rfloor)$ receives up to two non-coordinator vehicles nearest its target centroid from the largest donor $d^* = \arg\max_d n_d(t)$ provided $n_{d^*}(t) \ge n_{\mathrm{donor}} = \max(n_{\min} + 1, \lceil 0.80\,N/K \rceil)$. Next, in any group $k$ requiring leader replacement, the meta-coordinator promotes an eligible surviving member from $\mathcal{C}_k(t)$ (defined as $\{i \in \mathcal{A}(t) : \sigma_i(t) = k\}$ under destruction-only failover, and restricted to unjammed surviving members of $k$ during active jamming under heartbeat-timeout failover) using the \textbf{lowest-index} rule ($\min\{i \in \mathcal{C}_k(t)\}$, default across E1--E10); to test sensitivity to replacement geometry in single-leader failover, E1 and E5 also evaluate a \textbf{nearest-target-centroid} promotion rule ($\arg\min_{i \in \mathcal{C}_k(t)} \|\mathbf{p}_i(t) - \bar{\hat{\mathbf{q}}}_{\mathcal{T}_k}(t)\|_2$). In \emph{dynamic spatial re-clustering} (\textbf{SoS-Dyn}, tested in E8, E9b, and E10), each successful poll re-runs $k$-means on $\{\hat{\mathbf{q}}_j(t)\}$ seeded from prior centroids, sizes vehicle quotas proportionally to $|\mathcal{T}_k(t)| / M$, and reassigns surviving vehicles nearest updated centroids; unless heartbeat failover is also enabled, an existing coordinator $c_k$ is retained whenever it stays assigned to cluster $k$ even if currently jammed, whereas if $c_k$ was reassigned to another cluster or destroyed, the surviving member of $k$ nearest the updated centroid is promoted regardless of jam state (while jammed members receive no new local waypoints until exiting the jam disk).

\subsection{Disruption Mechanisms, Stratified Matrix, and Overhead Models}
\label{sec:stress_overhead}

Four disruption modes toggle independently: (1)~\textbf{kinetic attrition}, removing each surviving UAV independently with probability $p_{\mathrm{attrit}}$ per step for $t \ge t_{\mathrm{attrit}}$; (2)~\textbf{coordinator decapitation}, disabling $m \in \{0, \dots, K\}$ active coordinators ($c_0, \dots, c_{m-1}$; baseline $m = 1$) at $t = t_{\mathrm{decap}}$; (3)~\textbf{area-effect EW jamming}, blocking local C2 transmissions and receptions for all vehicles strictly within radius $r_{\mathrm{jam}}$ of $\mathbf{c}_{\mathrm{jam}}$ during $t \in [t_{\mathrm{jam}}, t_{\mathrm{jam}} + \Delta t_{\mathrm{jam}})$ without destroying them; and (4)~\textbf{common-mode vulnerability exploit}, assigning each UAV a class $v_i \in \{0, \dots, V - 1\}$ representing shared avionics, radio waveforms, firmware, or component supply chains \cite{avizienis1985nversion, joshi2026classification, niederkofler2025components}, and disabling $c \in \{0, \dots, V\}$ classes simultaneously at $t = t_{\mathrm{exploit}}$ (class~$0$ in E4; $c$ classes drawn uniformly at random without replacement per trial in E9a).

We compare \textbf{Homogeneous} ($V = 1$) against three $V$-class layouts ($V > 1$): \textbf{Hetero-Aligned} ($v_i = \sigma_i(0) \bmod V$, one uniform class per sub-swarm), \textbf{Hetero-Random} (equal fleet-wide class quotas shuffled randomly across all $N$ vehicles), and \textbf{Hetero-Stratified} (a balanced, Latin-square-like cyclic allocation diversifying initial coordinators via $v_{c_k(0)} = k \bmod V$ and bounding per-class counts in every sub-swarm to $\lfloor (N/K)/V \rfloor$ or $\lceil (N/K)/V \rceil$). For $N = 60, K = 6, V = 6$ (10 ranks per sub-swarm, rank~$0$ denoting initial coordinator $c_k(0)$), \textbf{Hetero-Stratified} yields the explicit $6 \times 10$ class matrix:
\begin{equation}
    \mathbf{V}_{\mathrm{strat}} =
    \begin{bmatrix}
        0 & 1 & 2 & 3 & 4 & 5 & 0 & 1 & 2 & 3 \\
        1 & 2 & 3 & 4 & 5 & 0 & 1 & 2 & 3 & 4 \\
        2 & 3 & 4 & 5 & 0 & 1 & 2 & 3 & 4 & 5 \\
        3 & 4 & 5 & 0 & 1 & 2 & 3 & 4 & 5 & 0 \\
        4 & 5 & 0 & 1 & 2 & 3 & 4 & 5 & 0 & 1 \\
        5 & 0 & 1 & 2 & 3 & 4 & 5 & 0 & 1 & 2
    \end{bmatrix}.
    \label{eq:strat_matrix}
\end{equation}
In Eq.~\eqref{eq:strat_matrix}, each sub-swarm holds two vehicles of four classes and one of the remaining two classes. Losing any fixed subset of $c$ classes removes a deterministically bounded count per sub-swarm ($1\text{--}2$ vehicles at $c = 1$, $2\text{--}4$ at $c = 2$, $4\text{--}6$ at $c = 3$, $6\text{--}8$ at $c = 4$, and $8\text{--}9$ at $c = 5$), with losses equal to $10c/6$ per sub-swarm in expectation over uniformly drawn $c$-class failure sets, while guaranteeing exactly $c$ initial sub-coordinators struck rather than random clusters.

Experiment~7 evaluates three C2 resource constraints with failover enabled at all $K \ge 1$: (i)~\textbf{dedicated airborne relay coordinators}, where active coordinators loiter above the centroid of their sub-swarm's telemetry-reachable (unjammed) surviving members as non-sensing C2 repeaters ($\mathcal{S}(t) = \mathcal{A}(t) \setminus \{c_k(t)\}$), tested under central $(50, 50)$, far-corner $(80, 80)$, and per-trial uniform random $[15, 85]^2$ jammer locations (alongside an all-member centroid check); (ii)~\textbf{shared-spectrum C2 contention}, scaling per-step local command delivery probability as $p_{\mathrm{tx}}(K) = \exp(-\alpha (K - 1))$ with unified $\alpha = 0.08$; and (iii)~\textbf{contested OTH meta-link}, sweeping $p_{\mathrm{meta}} \in [0, 1]$.

\subsection{Kinematic Coordinator-Replacement Timescale Criterion}
\label{sec:timescale_theory}

We estimate the maximum leaderless blackout duration $L$ tolerable before mobile targets escape frozen sensor disks. For turn jitter $\Delta\theta \sim \mathcal{U}(-\sigma_\theta, +\sigma_\theta)$, mean directional persistence per step is $\rho = \mathbb{E}[\cos\Delta\theta] = \sin(\sigma_\theta)/\sigma_\theta \approx 0.995$ at $\sigma_\theta = 0.18$~rad (worst-case step projection $\cos\sigma_\theta \approx 0.984$), so expected $n$-step forward displacement $v_{\mathrm{target}} \sum_{u=0}^{n-1} \rho^u$ falls just $3.7\%$ short of ballistic motion ($n\,v_{\mathrm{target}}$) over $15$~steps ($3.4\%$ over $14$~steps). Under our causal step update order (targets move first, then waypoint assignment, then vehicles move), an actively escorting UAV stands near its target's previous coordinate at the start of the strike step and therefore trails by roughly one target step ($v_{\mathrm{target}}$) when C2 drops at $t_0$. Once waypoints freeze, the target crosses the remaining $R - v_{\mathrm{target}}$ margin to the boundary of the frozen $R$-disk in characteristic escape time:
\begin{equation}
    \tau_{\mathrm{escape}} \;\approx\; \frac{R - v_{\mathrm{target}}}{v_{\mathrm{target}}},
    \qquad
    \Pi_{\mathrm{meta}} \;\equiv\; \frac{L}{\tau_{\mathrm{escape}}} \;=\; \frac{L\,v_{\mathrm{target}}}{R - v_{\mathrm{target}}}.
    \label{eq:tau_escape}
\end{equation}
At baseline parameters ($R = 10.0$~km, $v_{\mathrm{target}} = 0.7$~km/step), $\tau_{\mathrm{escape}} \approx 13.29$~steps. For $\Pi_{\mathrm{meta}} \le 1$ ($L \le \tau_{\mathrm{escape}}$), replacement promotion arrives before targets exit their frozen $R$-disks and faster UAV speed ($v_{\mathrm{drone}} > v_{\mathrm{target}}$) closes the drift seamlessly; for $\Pi_{\mathrm{meta}} > 1$, targets escape near $t_0 + \tau_{\mathrm{escape}}$, creating a coverage drop proportional to the leaderless fleet fraction ($100\%$ for SS + FO vs.\ $m / K$ for SoS).

\subsection{Parameters, Invariant CRN Streams, and Statistical Controls}
\label{sec:params_crn}

\begin{table}[t!]
    \centering\small
    \setlength{\tabcolsep}{5pt}
    \renewcommand{\arraystretch}{1.08}
    \caption{Default simulation parameters and experimental sweep ranges.}
    \label{tab:params}
    \begin{tabularx}{0.92\textwidth}{@{}>{\RaggedRight\arraybackslash}p{1.62in} >{\RaggedRight\arraybackslash}p{1.32in} >{\RaggedRight\arraybackslash}X@{}}
        \toprule
        \textbf{Parameter} & \textbf{Default Value} & \textbf{Per-Experiment Overrides \& Sweep Ranges} \\
        \midrule
        Arena \& launch & $100 \times 100$~km, south strip & $A = 100\sqrt{N/60}$~km with dispersed $[2,A{-}2]^2$ launch in E9b \\
        Fleet $N$ / Targets $M$ & $N = 60,\; M = 30$ & $M \in \{20,30,40\}$ (E7a); $N \in \{20,60,120,240\}$ with $M = N/2$ (E9b) \\
        Sensor radius $R$ & $10.0$~km ($< R$ strict) & Swept $R \in \{7.0, 10.0, 13.0\}$~km in E6a collapse test \\
        Step / Speeds & $1$~min; $2.0$ / $0.7$~km/step & $120$ / $42$~km/h; $v_{\mathrm{target}} \in \{0.55, 0.70, 1.00\}$~km/step in E6a \\
        Heading jitter $\sigma_\theta$ & $\pm 0.18$~rad/step & Persistence $\rho = \sin(\sigma_\theta)/\sigma_\theta \approx 0.995$; horizon $T_{\max}=200$ \\
        Sub-swarms $K$ \& arms & $K = 6$ (SoS), $1$ (SS) & $K \in \{1,2,3,6,10,15,30\}$ (E3, E7a; $+20$ in grid); SoS-Loc, $K{=}N/10$ (E9b) \\
        Supervisory repair & $\tau_{\mathrm{meta}} = 10$~steps & SS+FO (E1--E3, E5--E10); SS+HB-FO (E2, E5, E8--E10); SoS+HB-FO (E5, E8); SoS-Dyn (E8--E10); $L \in \{2,\dots,45\}$ (E6a) \\
        Rebalance thresholds & $n_{\min} = \max(1,\lfloor 0.60 N/K \rfloor)$ & Donor $n_{\mathrm{donor}} = \max(n_{\min}{+}1, \lceil 0.80 N/K \rceil)$ (static $K > 1$) \\
        Overhead / OTH link & $\alpha = 0$;\; $p_{\mathrm{meta}} = 1.0$ & Reachable relays, $\alpha \in \{0.04,0.08,0.12\}$, $p_{\mathrm{meta}} \in [0, 1]$ (E7); $p_{\mathrm{meta}}{=}0.10$ (E10) \\
        Attrition \& decapitation & $t_{\mathrm{attrit}}{=}30$, $t_{\mathrm{decap}}{=}60$ & $p_{\mathrm{attrit}}{=}0.0015$ (E3, E5, E7, E9b, E10); $t_{\mathrm{decap}} \in \{50,80,110,140\}$ (E1); $m \in \{0,\dots,6\}$ (E6b) \\
        EW jamming ($\Delta t_{\mathrm{jam}}{=}50$) & $r_{\mathrm{jam}} = 25$~km, $\mathbf{c}_{\mathrm{jam}}{=}(50,50)$ & $t_{\mathrm{jam}}{=}100$ ($r_{\mathrm{jam}}{=}25\sqrt{N/60}$ in E9b) or $80$ ($r_{\mathrm{jam}} \in \{0,\dots,50\}$, E2, E8); corner $(80,80)$ \& random $[15,85]^2$ (E7a) \\
        Vulnerability classes & $V = 1$ (default) & $V = 6$ in E4, E5, E7b, E9a, E10 ($t_{\mathrm{exploit}}{=}80$; random $c \in \{0,\dots,5\}$ in E9a) \\
        Monte Carlo design & $n = 50$ trials/cell & Paired CRN world/architecture streams (\path{BASE_SEED=2026}, BCa $9{,}999$) \\
        \bottomrule
    \end{tabularx}
\end{table}

Table~\ref{tab:params} summarizes all parameters and sweeps. In each trial $r \in \{0, \dots, 49\}$, \texttt{SeedSequence([2026, r])} spawns isolated \emph{world} and \emph{architecture} random streams. The world stream executes fixed-length draws independent of $K$ or $V$ (including a fixed 30-element uniform draw whose first $V$ entries rank randomized vulnerability classes, fixed 2D random jammer coordinates, both southern-strip and dispersed launch arrays, target turns, and per-step attrition arrays indexed strictly by vehicle ID $0,\dots,N-1$), guaranteeing identical target paths and per-vehicle attrition rolls across all compared configurations.

Single-arm estimates report 95\% Student-$t$ confidence intervals ($\bar{x} \pm t_{0.975,49}\,s/\sqrt{50}$, matching Tables~\ref{tab:summary_core}--\ref{tab:summary_exp}), supplemented in prose by labeled 9{,}999-resample bias-corrected and accelerated (BCa) bootstrap 95\% intervals (BCa~$[\cdot,\cdot]$) without truncation for skewed boundary-adjacent means near $0$ or $1$. Paired differences ($\Delta$) use a uniform $\text{Arm} - \text{Baseline}$ sign convention. Trace figures display the 50-run sample mean with $\pm 95\%$ Student-$t$ CI bands. Coverage plateaus are tested via paired Two One-Sided Tests (TOST) at a $\pm 2.0$~percentage-point ($\pm 0.02$) margin. Family-wise error rate across all $82$ primary hypothesis contrasts reported across E1--E10 is controlled via Holm--Bonferroni adjustment ($p_{\mathrm{Holm}}$); whenever an unadjusted two-sided paired-$t$ $p$-value is cited alongside $p_{\mathrm{Holm}}$ or for an auxiliary contrast, it is denoted uniformly as $p_{\mathrm{unadj}}$.

\section{Core Experiments: Separating Failover from Partitioning}
\label{sec:core_results}

\subsection{Experiment 1: Coordinator Decapitation Isolated}
\label{sec:exp1}

Experiment~1 isolates a single coordinator strike ($m = 1$) across strike timings $t_{\mathrm{decap}} \in \{\text{none}, 50,\allowbreak 80,\allowbreak 110,\allowbreak 140\}$ for SS, SS + FO ($\tau_{\mathrm{meta}} = 10$), and SoS ($K = 6$, $\tau_{\mathrm{meta}} = 10$), with attrition, jamming, and exploits disabled.

\begin{figure}[t!]
    \centering
    \includegraphics[width=0.98\textwidth]{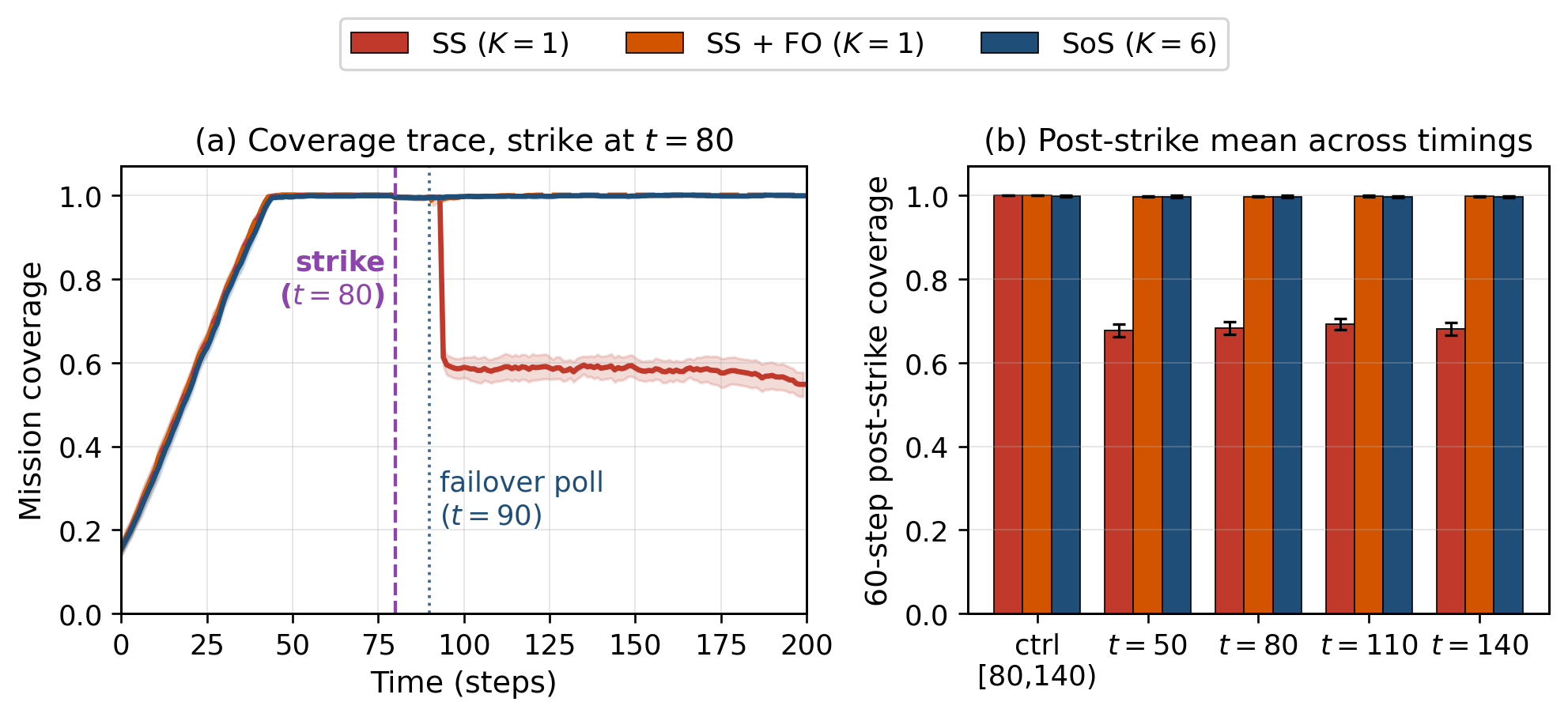}
    \caption{Isolated single-coordinator strike under fast, uncontested OTH polling ($\tau_{\mathrm{meta}} = 10 < \tau_{\mathrm{escape}} \approx 13.3$~steps). (a)~At $t = 80$, un-repaired SS holds near $1.00$ for $\approx 13$~steps before falling to a settled plateau of $0.581$, whereas both SS + FO and SoS ($K = 6$) promote a replacement at $t = 90$ and maintain continuity (mean $\pm 95\%$~CI). (b)~60-step post-strike coverage ($\pm 95\%$~CI; no-strike control scored on $[80, 140)$).}
    \label{fig:e1}
\end{figure}

Figure~\ref{fig:e1} separates leader replacement from spatial partitioning under fast, uncontested OTH supervision. Without leader replacement, SS loses $31.8$~percentage points (pp) over the 60-step post-strike window at $t_{\mathrm{decap}} = 80$, dropping from $1.000$ pre-strike to $0.682$~[0.668, 0.697] and settling to $0.581$~[0.567, 0.595] over $t \in [100, 200)$. Matching Eq.~\eqref{eq:tau_escape}, the trace in Figure~\ref{fig:e1}(a) remains flat for $13$~steps ($t \in [80, 92]$) before breaking at $t = 93$ ($\tau_{\mathrm{escape}} \approx 13.3$~steps). Once initial ingress converges ($t \ge 45$), un-repaired SS drops by $31.2$, $31.8$, $30.8$, and $32.0$~pp across $t_{\mathrm{decap}} = 50, 80, 110, 140$, crossing below half of pre-strike coverage in $31\text{--}45$ of $50$ trials (conditional mean $32.9\text{--}47.0$~steps), whereas coverage in both repaired arms never falls below half ($0/50$ trials, right-censored).

When SS receives the same off-board leader promotion at $\tau_{\mathrm{meta}} = 10$ ($p_{\mathrm{meta}} = 1.0$), \textbf{SS + FO} achieves $0.997$~[0.996, 0.998] (BCa $[0.995, 0.998]$) post-strike coverage under both lowest-index and nearest-centroid promotion rules, indistinguishable from \textbf{SoS ($K = 6$)} at $0.997$~[0.995, 0.999] (BCa $[0.994, 0.998]$; $\Delta = -0.01$~[$-0.26$, $+0.24$]~pp, $p_{\mathrm{Holm}} = 1.00$). Thus, the $+31.46$~pp gain over un-repaired SS ($p_{\mathrm{Holm}} = 4.2 \times 10^{-39}$) reflects rapid leader replacement rather than partitioning; $K > 1$ yields an architectural advantage only when C2 denial outstrips centralized failover (E2, E3, E5, E8) or when supervisory repair is slow or contested (E6, E7b).

\subsection{Experiment 2: Area-Effect EW Jamming and Heartbeat-Timeout Failover}
\label{sec:exp2}

Experiment~2 sweeps circular EW jamming radius $r_{\mathrm{jam}} \in \{0, 10, 20, 30, 40, 50\}$~km over $t \in [80, 130)$ without kinetic destruction, comparing destruction-only centralized control (\textbf{SS / SS + FO}, identical because jamming does not destroy live coordinators), heartbeat-timeout centralized failover (\textbf{SS + HB-FO}), and \textbf{SoS ($K = 6$)}.

\begin{figure}[t!]
    \centering
    \includegraphics[width=0.98\textwidth]{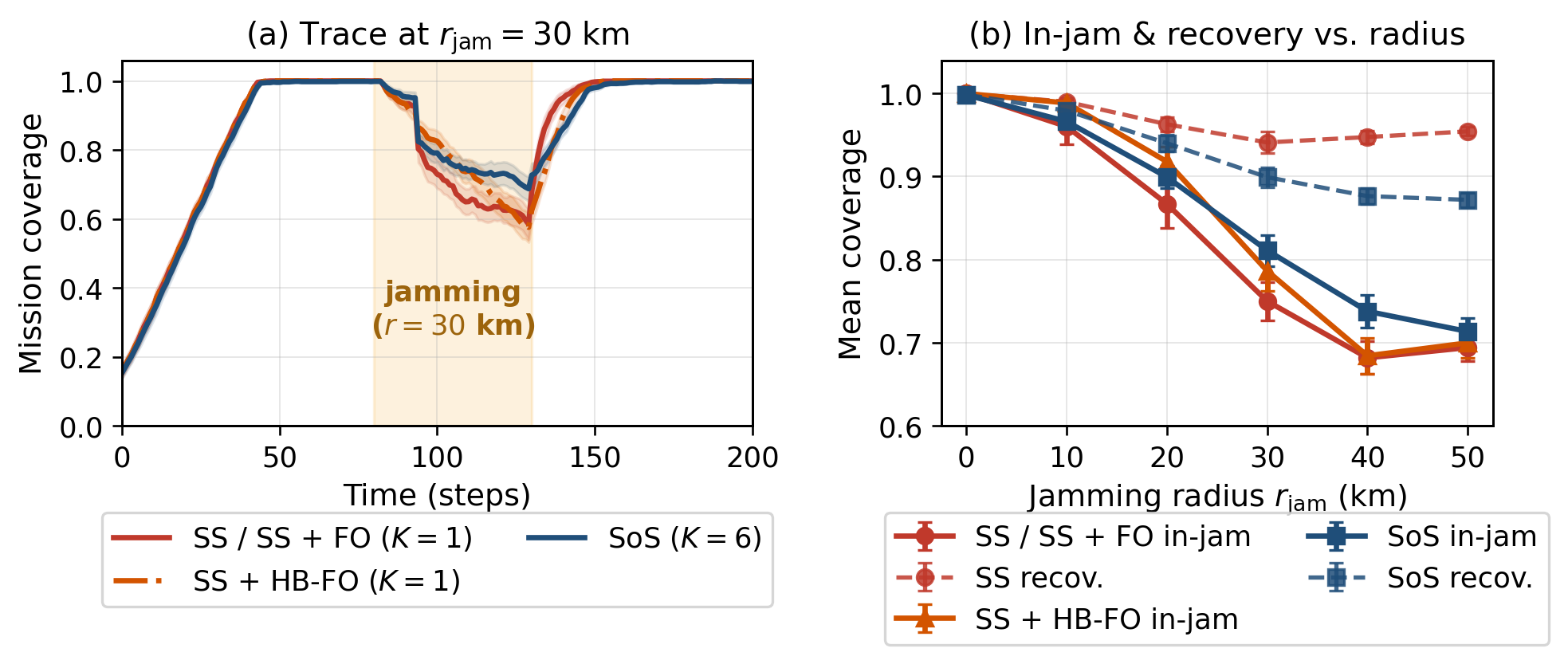}
    \caption{Area-effect EW jamming across centralized destruction-only failover (SS / SS + FO), heartbeat-timeout failover (SS + HB-FO), and SoS ($K = 6$). (a)~Coverage trace at $r_{\mathrm{jam}} = 30$~km (mean $\pm 95\%$~CI). (b)~In-jam ($t \in [80, 130)$, solid) and 30-step recovery ($t \in [130, 160)$, dashed) coverage ($\pm 95\%$~CI) versus jam radius.}
    \label{fig:e2}
\end{figure}

Figure~\ref{fig:e2}(b) shows a nonlinear S-shaped decline with jam radius, steepest across $r_{\mathrm{jam}} \in [10, 40]$~km as jammed area ($\pi r_{\mathrm{jam}}^2 / A^2$) grows from $3.1\%$ to $50.3\%$, then flattening between $40$ and $50$~km ($78.5\%$ area). Against destruction-only \textbf{SS / SS + FO}, SoS ($K = 6$) matches at $10$~km ($+0.61$~[$-1.31$, $+2.53$]~pp, n.s.) and maintains higher in-jam coverage across $r_{\mathrm{jam}} \in [20, 50]$~km: $+3.24$~[$+0.75$, $+5.73$]~pp at $20$~km ($p_{\mathrm{unadj}} = 0.012$), $+6.11$~[$+3.96$, $+8.26$]~pp at $30$~km ($0.811$ vs.\ $0.750$, $p_{\mathrm{Holm}} = 2.5 \times 10^{-5}$), $+5.60$~[$+3.53$, $+7.67$]~pp at $40$~km ($0.738$ vs.\ $0.682$, $p_{\mathrm{unadj}} = 1.7 \times 10^{-6}$), and $+1.94$~[$+0.81$, $+3.07$]~pp at $50$~km ($p_{\mathrm{unadj}} = 1.2 \times 10^{-3}$), because unjammed peripheral sub-coordinators continue tasking local vehicles whenever a central leader enters the jam disk.

Adding \textbf{SS + HB-FO} reveals the operational limits of centralized heartbeat promotion when promoted leaders continue serving as regular ground-sensing airframes. At narrow jam radii ($10\text{--}20$~km), promoting an unjammed vehicle after a missed supervisory poll ($0.32$~[0.16, 0.48] and $0.88$~[0.61, 1.15] promotions/trial) lifts centralized in-jam coverage to $0.989$ and $0.918$, edging static SoS ($\Delta(\text{SoS} - \text{SS+HB-FO}) = -2.23$~[$-3.15$, $-1.30$]~pp at $10$~km, $p_{\mathrm{unadj}} = 1.3 \times 10^{-5}$, with a nominal unadjusted $-1.85$~[$-3.58$, $-0.13$]~pp difference at $20$~km, $p_{\mathrm{unadj}} = 0.036$). At wider radii ($30\text{--}40$~km), however, because non-relay coordinators are tasked alongside other sensors (\S\ref{sec:exp7} separately evaluates non-sensing member-centroid relays), fleet-wide greedy matching repeatedly dispatches the newly promoted central leader toward uncovered targets inside the central jam zone, inducing repeated 10-step blackout cycles ($1.58$~[1.29, 1.87] promotions/trial at $30$~km; $2.42$~[2.12, 2.72] at $40$~km). Consequently, static SoS shows a non-significant $+2.46$~[$-0.05$, $+4.98$]~pp difference against SS + HB-FO at $30$~km ($p_{\mathrm{unadj}} = 0.055$, $p_{\mathrm{Holm}} = 1.00$, n.s.), significantly outperforms SS + HB-FO at $40$~km by $+5.35$~[$+2.99$, $+7.72$]~pp ($0.738$ vs.\ $0.684$, $p_{\mathrm{Holm}} = 1.2 \times 10^{-3}$), and holds a modest $+1.37$~[$+0.05$, $+2.69$]~pp edge at $50$~km ($p_{\mathrm{unadj}} = 0.043$).

During the 30-step post-jam recovery window ($t \in [130, 160)$, dashed curves), static-partition SoS lags SS by $-4.18$~[$-5.58$, $-2.78$]~pp at $30$~km ($p_{\mathrm{Holm}} = 1.0 \times 10^{-5}$) and $-8.25$~[$-9.09$, $-7.41$]~pp at $50$~km ($0.872$ vs.\ $0.954$, $p_{\mathrm{Holm}} = 4.2 \times 10^{-23}$). This delay stems from \textbf{static target-partition rigidity}: after 130 steps of random-walk diffusion, $K = 1$ matches every target to its nearest vehicle fleet-wide, whereas static SoS forces each sub-swarm to transit across neighboring sectors toward its initial $t = 0$ target subset.

\subsection{Experiment 3: Granularity Sweep, Window Decomposition, and Equivalence}
\label{sec:exp3}

Experiment~3 sweeps $K \in \{1, 2, 3, 6, 10, 15, 30\}$ under zero local overhead alongside SS + FO ($K = 1$) across combined disruptions: attrition ($t \ge 30$), decapitation ($t = 60$), and central jamming ($t \in [100, 150)$, $r_{\mathrm{jam}} = 25$~km).

\begin{figure}[t!]
    \centering
    \includegraphics[width=0.98\textwidth]{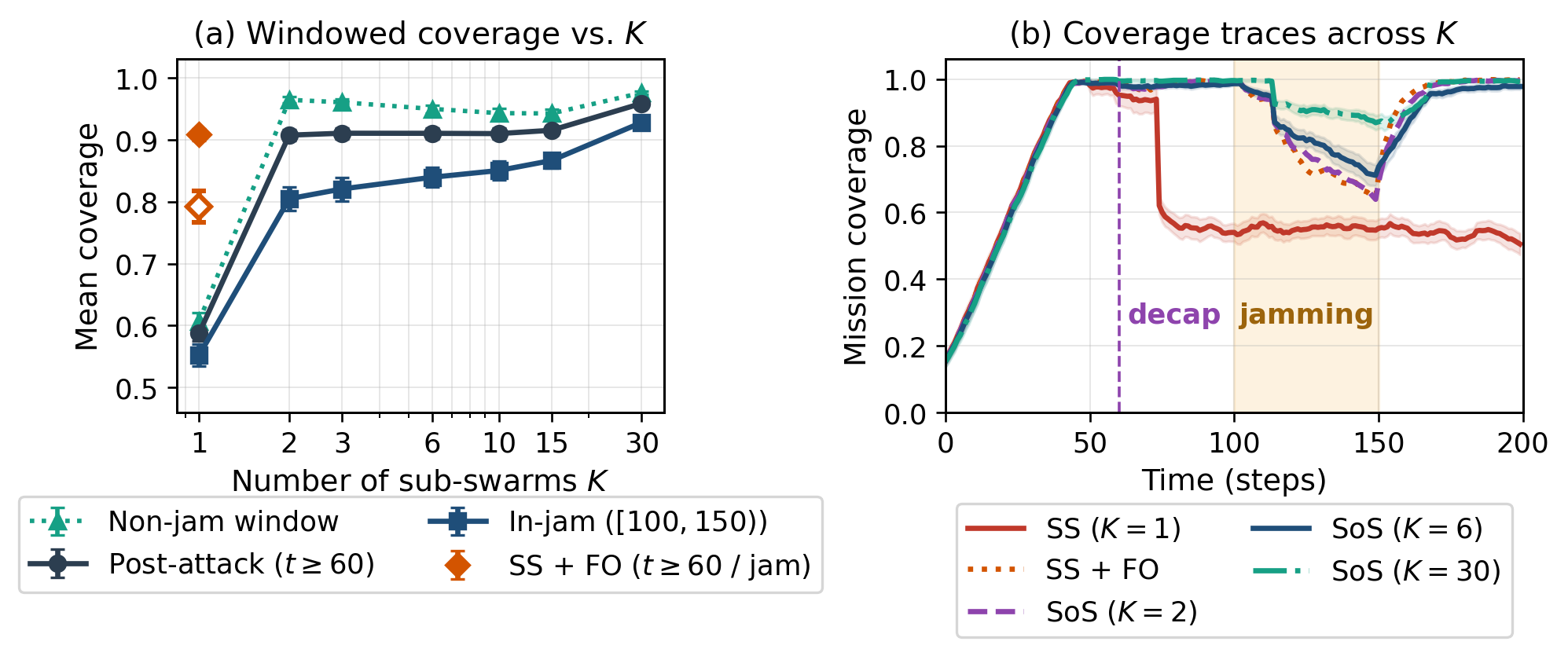}
    \caption{Zero-overhead granularity sweep decomposed by window. (a)~Overall post-attack coverage ($t \ge 60$) forms a TOST-verified equivalence plateau across $K \in \{2,\dots,15\}$ balancing opposing window trends: in-jam coverage ($t \in [100, 150)$) trends upward from $K = 3$ and significantly exceeds destruction-only SS + FO (open diamond) after Holm adjustment for $K \ge 6$, while non-jam coverage gently declines from $K = 2$ to $K = 15$ under static sectors. (b)~Mean $\pm 95\%$~CI traces.}
    \label{fig:e3}
\end{figure}

Figure~\ref{fig:e3}(a) resolves two countervailing mechanisms across $K$:
\begin{enumerate}[leftmargin=*, itemsep=2pt, topsep=2pt]
    \item \textbf{TOST equivalence plateau ($K \in \{2,\dots,15\}$):} Restoring lost leadership lifts overall post-attack coverage ($t \ge 60$) from $0.587$ (un-repaired SS) to $0.908$ (SS + FO) and $0.907$ ($K = 2$, $+31.99$~pp over SS, $p_{\mathrm{Holm}} = 1.5 \times 10^{-38}$). Across $K \in \{2, 3, 6, 10, 15\}$, overall post-attack coverage stays within $0.907\text{--}0.915$, and paired TOST tests against $K = 2$ within $\pm 2.0$~pp confirm formal equivalence for $K = 3$ ($+0.31$~pp, $p_{\mathrm{TOST}} = 2.6 \times 10^{-4}$), $K = 6$ ($+0.29$~pp, $p_{\mathrm{TOST}} = 4.4 \times 10^{-5}$), $K = 10$ ($+0.25$~pp, $p_{\mathrm{TOST}} = 1.1 \times 10^{-3}$), and $K = 15$ ($+0.79$~pp, $p_{\mathrm{TOST}} = 3.1 \times 10^{-3}$).
    \item \textbf{Opposing in-jam and non-jam window slopes:} During jamming ($t \in [100, 150)$), $K = 2$ ($0.805$, $+1.27$~pp) and $K = 3$ ($0.821$, $+2.85$~pp, $p_{\mathrm{unadj}} = 0.010, p_{\mathrm{Holm}} = 0.27$, n.s.) do not survive multiplicity adjustment against destruction-only SS + FO ($0.792$), whereas for $K \ge 6$ in-jam coverage significantly exceeds SS + FO, reaching $0.839$ ($K = 6$, $+4.73$~[$+2.70$, $+6.77$]~pp, $p_{\mathrm{Holm}} = 8.3 \times 10^{-4}$), $0.866$ ($K = 15$, $+7.43$~[$+5.18$, $+9.68$]~pp), and $0.928$ ($K = 30$, $+13.58$~[$+11.21$, $+15.94$]~pp). Conversely, across the 90 non-jammed steps ($[60, 100) \cup [150, 200)$), static sector boundaries trim matching efficiency from $0.973$ (SS + FO) and $0.964$ ($K = 2$) to $0.950$ ($K = 6$) and $0.942$ ($K = 15$), before $K = 30$ ($0.976$) assigns one two-drone pair per target while ignoring relay and spectrum costs (\S\ref{sec:exp7}).
\end{enumerate}

\subsection{Experiment 4: Common-Mode Vulnerability Exploit and Intra-Swarm Mixing}
\label{sec:exp4}

Experiment~4 evaluates a class-0 vulnerability exploit at $t_{\mathrm{exploit}} = 80$ across four $K = 6$ SoS compositions: \textbf{Homogeneous} ($V = 1$), \textbf{Hetero-Aligned} ($V = 6$), \textbf{Hetero-Random} ($V = 6$), and \textbf{Hetero-Stratified} ($V = 6$, Eq.~\ref{eq:strat_matrix}).

\begin{figure}[t!]
    \centering
    \includegraphics[width=0.98\textwidth]{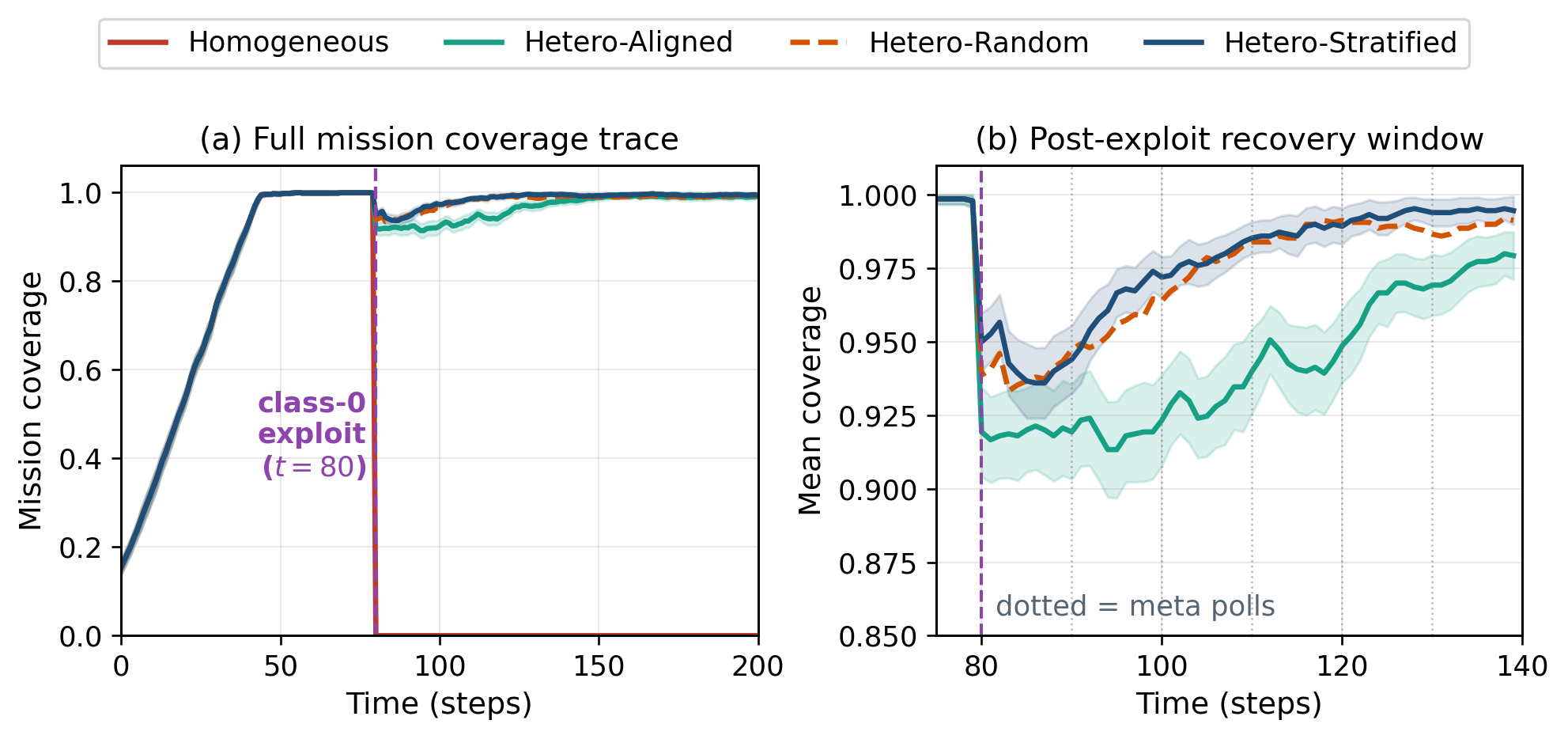}
    \caption{C2 federation requires platform diversity against common-mode exploits, and intra-swarm mixing outperforms sector alignment. (a)~Full trace (mean $\pm 95\%$~CI): Homogeneous collapses from $0.999$ to $0.000$ at $t = 80$. (b)~Zoomed recovery window ($t \in [75, 140)$): Hetero-Aligned loses an entire 10-drone sector and recovers across meta-coordinator polls (dotted lines), whereas Hetero-Stratified absorbs $1\text{--}2$ losses per sub-swarm locally with zero handoffs.}
    \label{fig:e4}
\end{figure}

Figure~\ref{fig:e4} demonstrates two compositional rules. First, federated C2 without platform diversity fails completely under a monoculture exploit: \textbf{Homogeneous} drops from $0.999$ (BCa 95\% CI $[0.995, 1.000]$) pre-exploit to $0.000$. Second, although all three $V = 6$ layouts lose 10 vehicles ($16.7\%$), \textbf{Hetero-Stratified} achieves $0.976$~[0.972, 0.980] 60-step post-exploit coverage versus $0.941$~[0.933, 0.950] for \textbf{Hetero-Aligned}, a $+3.48$~[$+2.54$, $+4.43$]~pp improvement ($p_{\mathrm{Holm}} = 7.2 \times 10^{-8}$; per-run minimum $0.909$ vs.\ $0.871$). Under Hetero-Aligned, sub-swarm~$0$ loses all 10 vehicles at once, requiring $6.00$ cross-swarm donor transfers across $t \in \{90, 100, 110\}$. Under Hetero-Stratified, every sub-swarm retains $8\text{--}9$ active vehicles ($\ge n_{\min} = 6$), requiring \textbf{$0.00$ cross-swarm handoffs} and $1.00$ leader promotion. Mean coverage for Hetero-Stratified and \textbf{Hetero-Random} ($0.972$~[0.966, 0.979]) is formally equivalent within $\pm 2.0$~pp ($\Delta = +0.39$~[$-0.25$, $+1.02$]~pp, $p_{\mathrm{Holm}} = 1.00$, paired TOST $p_{\mathrm{TOST}} = 2.5 \times 10^{-6}$), though deterministic stratification eliminates occasional random rebalancing ($0.16$ handoffs/trial in Random).

\subsection{Experiment 5: Combined Stress, Failover Triggers, and Promotion Rules}
\label{sec:exp5}

Experiment~5 combines attrition ($t \ge 30$), decapitation ($t = 60$), and EW jamming ($t \in [100, 150)$, $r_{\mathrm{jam}} = 25$~km) across SS, SS + FO, SS + HB-FO, and SoS ($K = 6$, Hetero-Stratified), testing both lowest-index and nearest-centroid promotion rules.

\begin{figure}[t!]
    \centering
    \includegraphics[width=0.98\textwidth]{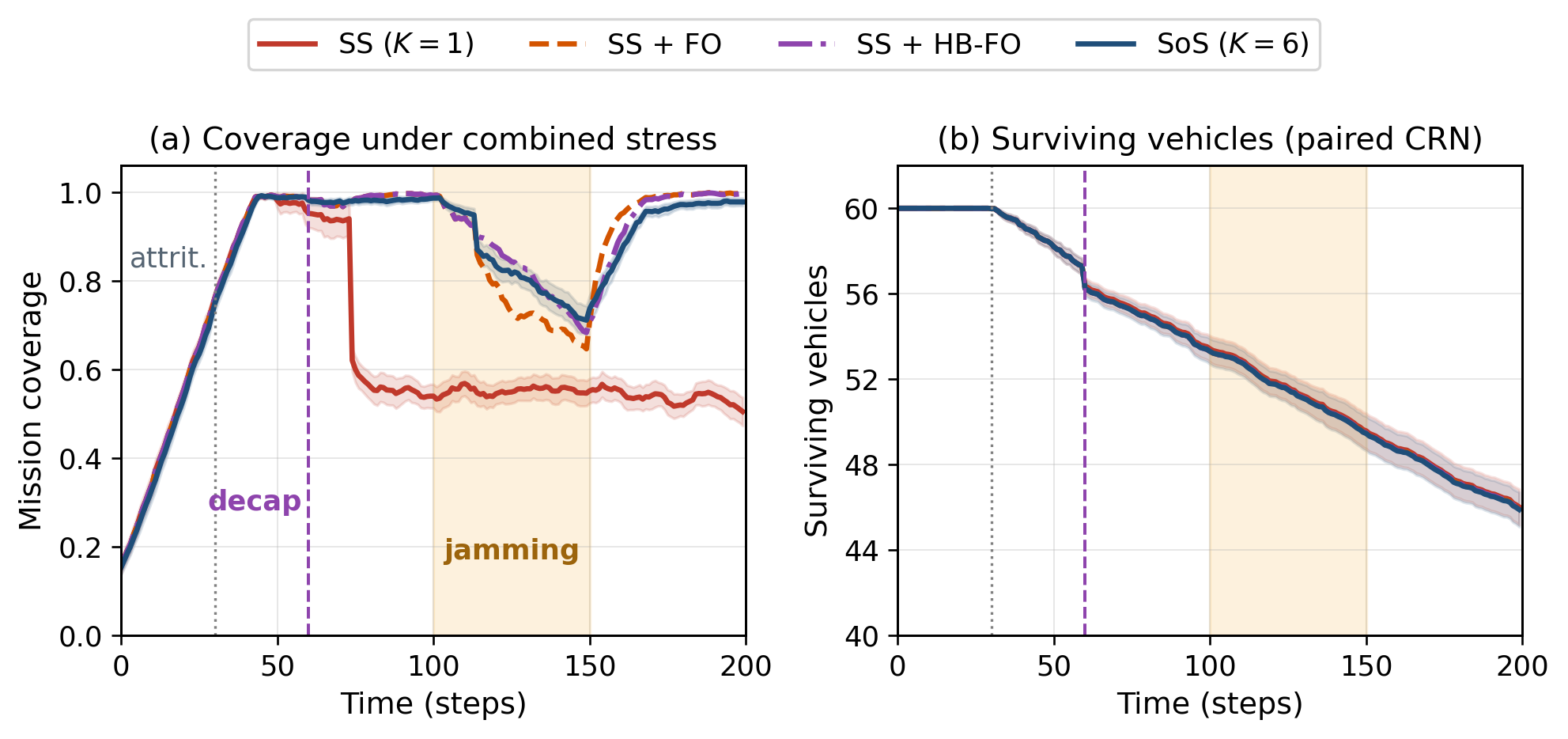}
    \caption{Combined multi-stress integration across SS ($K = 1$), destruction-only SS + FO, heartbeat-timeout SS + HB-FO, and SoS ($K = 6$). (a)~Coverage traces (mean $\pm 95\%$~CI): SoS beats destruction-only SS + FO by $+4.73$~pp in-jam, while centralized SS + HB-FO matches SoS in-jam at $r_{\mathrm{jam}} = 25$~km under ideal OTH polling. (b)~Surviving vehicle counts (integer y-ticks) match identically in $44/50$ trials ($\approx 45.9\text{--}46.0$ alive at $t = 199$).}
    \label{fig:e5}
\end{figure}

\begin{table}[t!]
\centering\footnotesize
\setlength{\tabcolsep}{4pt}
\renewcommand{\arraystretch}{0.95}
\setlength{\aboverulesep}{0.35ex}
\setlength{\belowrulesep}{0.35ex}
\caption{Summary of core experimental metrics across Experiments 1--5 ($n = 50$ CRN-paired trials/cell, 95\% Student-$t$ CIs). Bold $\bm{\Delta}$ rows denote statistically significant differences after family-wise Holm--Bonferroni adjustment ($p_{\mathrm{Holm}} < 0.05$, $m = 82$); unbolded $\Delta$ rows have $p_{\mathrm{Holm}} \ge 0.05$ or report TOST equivalence / CRN survivor-count checks.}
\label{tab:summary_core}
\begin{tabularx}{0.92\textwidth}{@{}>{\RaggedRight\arraybackslash}X >{\RaggedRight\arraybackslash}p{1.48in} r l@{}}
\toprule
\textbf{Experiment / Metric} & \textbf{Condition} & \textbf{Mean} & \textbf{95\% CI} \\
\midrule
\multicolumn{4}{@{}p{0.92\textwidth}@{}}{\textit{E1: Coordinator decapitation isolated, strike at $t = 80$ ($\tau_{\mathrm{meta}} = 10 < \tau_{\mathrm{escape}}$)}} \\
\hspace*{0.8em}SS ($K=1$)                       & post-strike ($[80,140)$) & 0.682 & [0.668, 0.697] \\
\hspace*{0.8em}SS + FO ($K=1$)                  & post-strike ($[80,140)$) & 0.997 & [0.996, 0.998] \\
\hspace*{0.8em}SoS ($K=6$)                      & post-strike ($[80,140)$) & 0.997 & [0.995, 0.999] \\
\textbf{\hspace*{0.8em}$\bm{\Delta}$ SoS $-$ SS} & \textbf{post-strike ($[80,140)$)} & $\boldsymbol{+0.315}$ & $\boldsymbol{[+0.300,\,+0.329]}$ \\
\hspace*{0.8em}$\Delta$ SoS $-$ (SS + FO)       & post-strike ($[80,140)$) & $0.000$ & [$-0.003$, $+0.002$] \\
\midrule
\multicolumn{4}{@{}p{0.92\textwidth}@{}}{\textit{E2: Area-effect EW jamming isolated ($t \in [80, 130)$)}} \\
\hspace*{0.8em}SS / SS + FO ($K=1$)             & in-jam ($r_{\mathrm{jam}}{=}30$~km) & 0.750 & [0.727, 0.773] \\
\hspace*{0.8em}SS + HB-FO ($K=1$)               & in-jam ($r_{\mathrm{jam}}{=}30$~km) & 0.786 & [0.763, 0.810] \\
\hspace*{0.8em}SoS ($K=6$)                      & in-jam ($r_{\mathrm{jam}}{=}30$~km) & 0.811 & [0.792, 0.830] \\
\textbf{\hspace*{0.8em}$\bm{\Delta}$ SoS $-$ (SS / SS + FO)} & \textbf{in-jam ($r_{\mathrm{jam}}{=}30$~km)} & $\boldsymbol{+0.061}$ & $\boldsymbol{[+0.040,\,+0.083]}$ \\
\hspace*{0.8em}$\Delta$ SoS $-$ (SS + HB-FO)    & in-jam ($r_{\mathrm{jam}}{=}30$~km) & $+0.025$ & [$-0.001$, $+0.050$] \\
\textbf{\hspace*{0.8em}$\bm{\Delta}$ SoS $-$ (SS + HB-FO)} & \textbf{in-jam ($r_{\mathrm{jam}}{=}40$~km)} & $\boldsymbol{+0.054}$ & $\boldsymbol{[+0.030,\,+0.077]}$ \\
\textbf{\hspace*{0.8em}$\bm{\Delta}$ SoS $-$ SS} & \textbf{recovery ($r_{\mathrm{jam}}{=}50$~km)} & $\boldsymbol{-0.083}$ & $\boldsymbol{[-0.091,\,-0.074]}$ \\
\midrule
\multicolumn{4}{@{}p{0.92\textwidth}@{}}{\textit{E3: Granularity sweep, zero-overhead baseline (windowed \& TOST equivalence)}} \\
\hspace*{0.8em}SoS ($K=2$)                      & post-attack ($t \ge 60$) & 0.907 & [0.898, 0.916] \\
\textbf{\hspace*{0.8em}$\bm{\Delta}$ SoS($K{=}2$) $-$ SS} & \textbf{post-attack ($t \ge 60$)} & $\boldsymbol{+0.320}$ & $\boldsymbol{[+0.305,\,+0.335]}$ \\
\hspace*{0.8em}$\Delta\;K{=}6 - K{=}2$ (TOST $p{=}4.4{\times}10^{-5}$) & post-attack ($\pm 0.02$ eq.) & $+0.003$ & [$-0.005$, $+0.011$] \\
\midrule
\multicolumn{4}{@{}p{0.92\textwidth}@{}}{\textit{E4: Common-mode vulnerability exploit at $t = 80$ ($K = 6, V = 6$)}} \\
\hspace*{0.8em}Homogeneous ($V=1$)              & post-exploit ($[80,140)$) & 0.000 & [0.000, 0.000] \\
\hspace*{0.8em}Hetero-Aligned                   & post-exploit ($[80,140)$) & 0.941 & [0.933, 0.950] \\
\hspace*{0.8em}Hetero-Random                    & post-exploit ($[80,140)$) & 0.972 & [0.966, 0.979] \\
\hspace*{0.8em}Hetero-Stratified                & post-exploit ($[80,140)$) & 0.976 & [0.972, 0.980] \\
\textbf{\hspace*{0.8em}$\bm{\Delta}$ Stratified $-$ Aligned} & \textbf{post-exploit ($[80,140)$)} & $\boldsymbol{+0.035}$ & $\boldsymbol{[+0.025,\,+0.044]}$ \\
\midrule
\multicolumn{4}{@{}p{0.92\textwidth}@{}}{\textit{E5: Combined multi-stress integration (attrition + decapitation + jamming)}} \\
\hspace*{0.8em}SS + FO ($K=1$)                  & in-jam ($[100,150)$)     & 0.792 & [0.767, 0.817] \\
\textbf{\hspace*{0.8em}$\bm{\Delta}$ SoS($K{=}6$) $-$ (SS + FO)} & \textbf{in-jam ($[100,150)$)} & $\boldsymbol{+0.047}$ & $\boldsymbol{[+0.027,\,+0.068]}$ \\
\hspace*{0.8em}$\Delta$ SoS($K{=}6$) $-$ (SS + HB-FO) & in-jam ($[100,150)$) & $-0.006$ & [$-0.025$, $+0.014$] \\
\hspace*{0.8em}SS ($K=1$)                       & recovery ($[150,200)$)   & 0.538 & [0.520, 0.557] \\
\textbf{\hspace*{0.8em}$\bm{\Delta}$ SoS($K{=}6$) $-$ SS} & \textbf{recovery ($[150,200)$)} & $\boldsymbol{+0.387}$ & $\boldsymbol{[+0.368,\,+0.406]}$ \\
\hspace*{0.8em}$\Delta$ SoS($K{=}6$) $-$ SS surviving UAVs & $t = 199$ ($44/50$ exact $0$) & $-0.120$ & [$-0.213$, $-0.027$] \\
\bottomrule
\end{tabularx}
\end{table}

Figure~\ref{fig:e5} and Table~\ref{tab:summary_core} synthesize the combined-stress findings. Before $t = 60$ (30 attrition steps with theoretical per-leader loss probability $1 - (1 - 0.0015)^{30} = 4.40\%$, expected $2.20/50$ trials, upper-tail $\mathbb{P}(X \ge 6) = 0.022$), random attrition eliminated SS's initial coordinator in $6$ of $50$ trials under the fixed seed, lowering un-repaired SS pre-strike coverage ($t \in [50, 60)$) to $0.974$ (BCa 95\% CI $[0.937, 0.987]$) versus $0.990$ (BCa $[0.985, 0.994]$) for SS + FO and $0.988$ (BCa $[0.983, 0.993]$) for SoS. Those same $6$ trials account for the only vehicle-count differences at $t = 199$ ($45.90$ SoS vs.\ $46.02$ SS; $\Delta = -0.120$~[$-0.213$, $-0.027$] vehicles, per-trial SD $0.33$, with exact zero difference in $44$ of $50$ trials because vehicle-ID attrition rolls match identically and un-repaired SS had no live leader left to strike at $t = 60$ in those $6$ runs).

Comparing C2 mechanisms after $t = 60$ highlights the interplay of failover trigger and promotion geometry. Against destruction-only \textbf{SS + FO}, \textbf{SoS ($K = 6$)} gains $+4.73$~[$+2.70$, $+6.77$]~pp during jamming ($0.839$ vs.\ $0.792$, $p_{\mathrm{Holm}} = 8.3 \times 10^{-4}$), trails SS + FO by $-3.69$~pp during static-sector recovery ($0.925$ vs.\ $0.962$, while beating un-repaired SS's $0.538$~[0.520, 0.557] by $+38.69$~pp), and reaches statistical parity overall post-attack ($0.910$ vs.\ $0.908$, $\Delta = +0.20$~[$-0.68$, $+1.09$]~pp, $p_{\mathrm{Holm}} = 1.00$, n.s.). Switching promotion from lowest-index to nearest-target-centroid leaves SoS unchanged ($0.838$ in-jam, $0.910$ overall), but lowers destruction-only SS + FO in-jam coverage from $0.792$ to $0.740$ because the theater target centroid lies near $(50, 50)$ inside the subsequent jam zone. Conversely, enabling heartbeat-timeout failover (\textbf{SS + HB-FO}) under ideal OTH links ($p_{\mathrm{meta}} = 1.0$) replaces the jammed central leader ($2.34$~[2.09, 2.59] promotions/trial) with an unjammed vehicle, lifting centralized in-jam coverage at $r_{\mathrm{jam}} = 25$~km to $0.845$ ($0.866$ with nearest-centroid promotion) and matching SoS in-jam ($\Delta = -0.55$~[$-2.47$, $+1.37$]~pp, $p_{\mathrm{Holm}} = 1.00$, n.s.; diagnostic \textbf{SoS + HB-FO} reaches $0.870$~[0.855, 0.886] in-jam and $0.924$~[0.915, 0.933] post-attack).

\section{Architectural Extensions and Assumption Sensitivity (E6--E10)}
\label{sec:expansions}

\subsection{Experiment 6: Escape-Time Collapse and Multi-Leader Strikes}
\label{sec:exp6}

Experiment~6(a) enforces exact realized blackout intervals $L \in \{2, 5, 8, 10\text{--}18, 20\text{--}25, 30, 45\}$~steps (1-step resolution across both $L = 10\text{--}18$ and $L = 20\text{--}25$) across four $(R, v_{\mathrm{target}})$ settings for SoS ($K = 6, m = 3$) plus SS + FO ($K = 1, m = 1$) at baseline kinematics.

\begin{figure}[t!]
    \centering
    \includegraphics[width=0.98\textwidth]{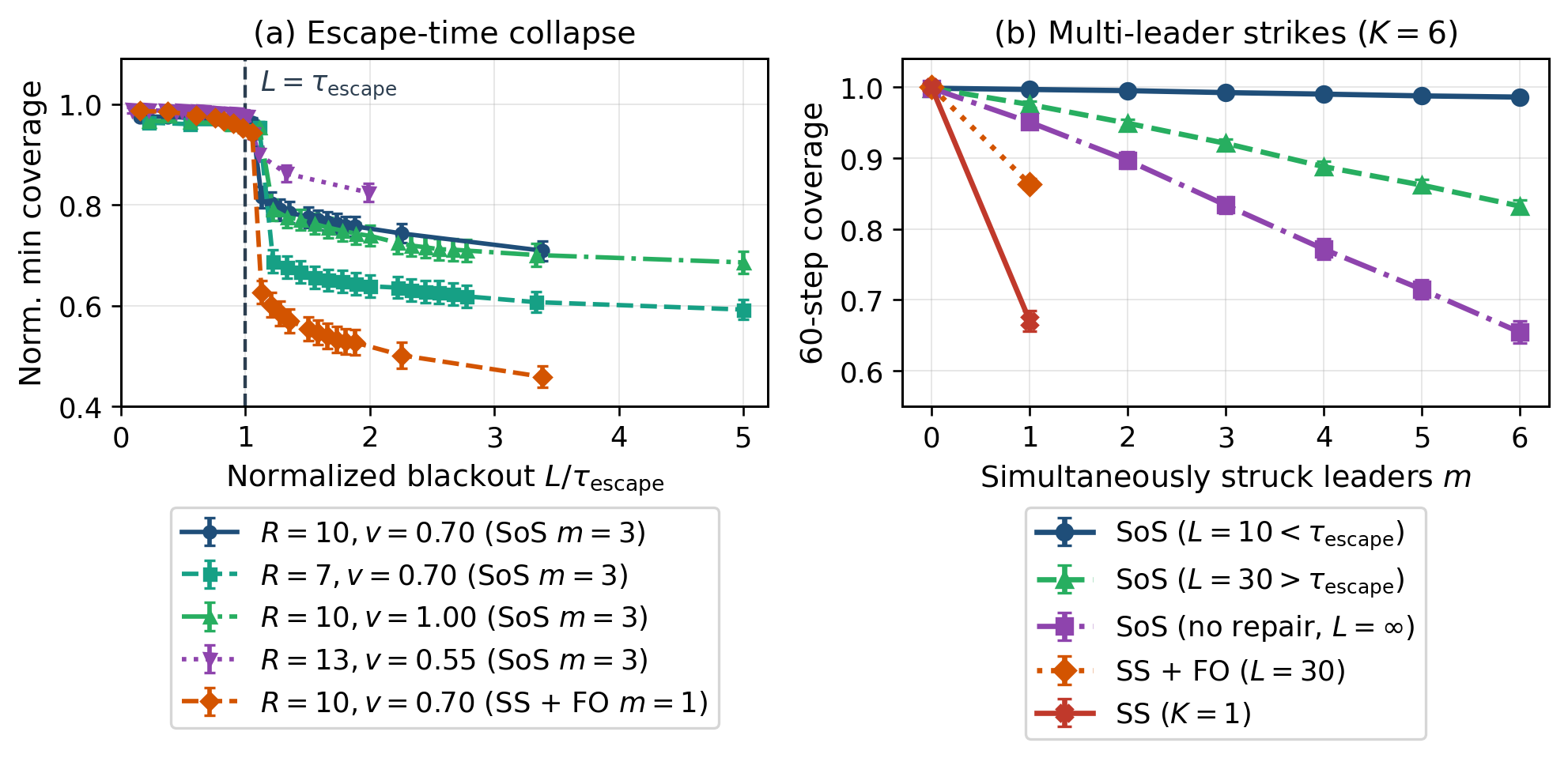}
    \caption{Verification of the kinematic escape-time criterion $\tau_{\mathrm{escape}} = (R - v_{\mathrm{target}})/v_{\mathrm{target}}$. (a)~Post-strike minimum coverage normalized by pre-strike coverage ($\bar{C}_{[50,60)}$, $\pm 95\%$~CI) across four $(R, v_{\mathrm{target}})$ settings out to $L / \tau_{\mathrm{escape}} = 5.0$: the cliff onset collapses onto $L / \tau_{\mathrm{escape}} \approx 1.02\text{--}1.22$, whereas post-cliff trough depth increases with sensor radius $R$. (b)~60-step post-strike coverage versus simultaneous leader strikes $m \in \{0,\dots,6\}$.}
    \label{fig:e6}
\end{figure}

Figure~\ref{fig:e6}(a) confirms dimensionless collapse of the \emph{cliff onset} onto $\Pi_{\mathrm{meta}} = L / \tau_{\mathrm{escape}}$ across all four $(R, v_{\mathrm{target}})$ pairs out to $L = 45$, while post-cliff trough depth for $\Pi_{\mathrm{meta}} > 1$ increases monotonically with sensor radius $R$ ($\approx 0.64$ at $R = 7$~km vs.\ $\approx 0.74\text{--}0.76$ at $R = 10$~km vs.\ $\approx 0.83$ at $R = 13$~km near $L/\tau_{\mathrm{escape}} \approx 2$, because larger frozen $R$-disks cover more incidental passing targets during a blackout): at $(10, 0.70)$ ($\tau_{\mathrm{escape}} = 13.29$), raw minimum coverage holds at $0.961$ through $L = 14$ ($1.05\,\tau_{\mathrm{escape}}$) and drops to $0.813$ at $L = 15$ ($1.13\,\tau_{\mathrm{escape}}$); at $(7, 0.70)$ and $(10, 1.00)$ ($\tau_{\mathrm{escape}} = 9.00$), the cliff falls between $L = 10$ ($1.11\,\tau_{\mathrm{escape}}$, $0.950\text{--}0.951$) and $L = 11$ ($1.22\,\tau_{\mathrm{escape}}$, $0.685\text{--}0.789$); and at $(13, 0.55)$ ($\tau_{\mathrm{escape}} = 22.64$), coverage bends more gradually after $L = 23$ ($1.02\,\tau_{\mathrm{escape}}$, $0.976$), declining across $L = 24\text{--}25$ ($1.06\text{--}1.10\,\tau_{\mathrm{escape}}$, $0.941 \to 0.901$) to $0.824$ at $L = 45$ ($1.99\,\tau_{\mathrm{escape}}$). Once blackout exceeds escape ($L = 30, m = 1$ at baseline), spatial partitioning contains blast radius dramatically relative to \textbf{SS + FO}: \textbf{SoS ($K = 6$)} holds $0.910$~[0.897, 0.923] minimum coverage versus $0.501$~[0.476, 0.527] for SS + FO ($\Delta = +40.87$~[$+38.10$, $+43.63$]~pp, $p_{\mathrm{Holm}} = 4.0 \times 10^{-31}$) and $0.975$ versus $0.864$ 60-step post-strike mean ($\Delta = +11.18$~[$+10.33$, $+12.03$]~pp, $p_{\mathrm{Holm}} = 6.4 \times 10^{-29}$). In Figure~\ref{fig:e6}(b), across $m \in \{0,\dots,6\}$ simultaneous strikes, fast repair ($L = 10$) degrades at $-0.22$~pp/strike ($0.986$ at $m = 6$), slow repair ($L = 30$) degrades at $-2.81$~pp/strike ($0.832$ at $m = 6$), and no repair ($L = \infty$) degrades at $-5.81$~pp/strike ($0.654$ at $m = 6$).

\subsection{Experiment 7: Coordination Overhead, Jammer Location, and Contested OTH Links}
\label{sec:exp7}

Experiment~7 enables supervisory failover at all $K \in \{1, 2, 3, 6, 10, 15, 30\}$ and evaluates unified contention ($\alpha = 0.08$), reachable-member-centroid relays across three jammer geometries, an extended $3 \times 3$ $(N/M) \times \alpha$ grid up to $K = 30$, and degraded OTH polling ($p_{\mathrm{meta}} \in [0, 1]$).

\begin{figure}[t!]
    \centering
    \includegraphics[width=0.98\textwidth]{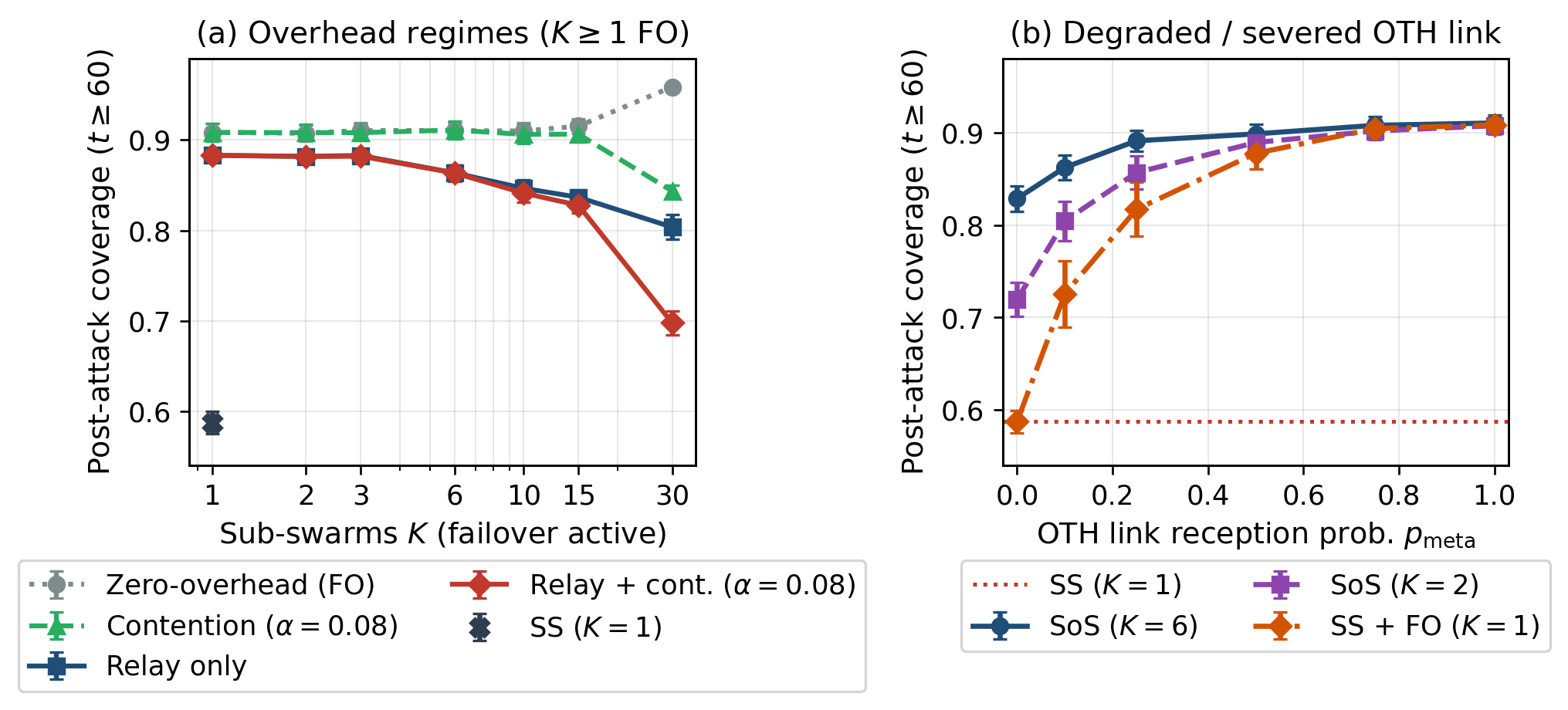}
    \caption{Coordination overhead and OTH supervisory reliability jointly govern sub-swarm granularity. (a)~With ideal OTH failover at all $K \ge 1$ ($p_{\mathrm{meta}} = 1.0, N/M = 2$), relay and contention ($\alpha = 0.08$) decline gradually across $K = 1\text{--}6$ ($0.883$ to $0.863$) before collapsing at $K = 30$ ($0.698$). (b)~As OTH reception $p_{\mathrm{meta}}$ degrades (zero local overhead), SS + FO falls toward un-repaired SS ($0.587$), whereas SoS ($K = 6$) retains $0.829$ at $p_{\mathrm{meta}} = 0$ ($+24.12$~pp).}
    \label{fig:e7}
\end{figure}

Figure~\ref{fig:e7} and our sensitivity sweeps resolve four structural effects:
\begin{itemize}[leftmargin=*, itemsep=2pt, topsep=2pt]
    \item \textbf{Gradual low-$K$ decline vs.\ high-$K$ contention collapse:} Under contention alone ($\alpha = 0.08$), coverage holds near $0.906\text{--}0.911$ across $K = 1\text{--}15$ before falling to $0.843$ at $K = 30$ ($p_{\mathrm{tx}}(30) \approx 0.098$). Under combined relay + contention ($\alpha = 0.08$, ideal OTH $p_{\mathrm{meta}} = 1.0$), post-attack coverage declines gradually from $0.883$ at $K = 1$ across $0.882$ ($K = 2$) and $0.882$ ($K = 3$) to $0.863$ at $K = 6$ ($\Delta(K{=}6 - K{=}1) = -1.95$~[$-2.92$, $-0.99$]~pp, $p_{\mathrm{Holm}} = 5.4 \times 10^{-3}$), then plunges at $K = 30$ to $0.698$ ($\Delta(K{=}6 - K{=}30) = +16.58$~[$+15.13$, $+18.03$]~pp, $p_{\mathrm{Holm}} = 4.5 \times 10^{-26}$).
    \item \textbf{Relay jam exposure across central, corner, and randomized jammers:} Under the central $(50, 50)$ jammer, non-jam relay-only coverage decreases from $0.975$ at $K = 1$ (statistically indistinguishable from $0.973$ zero-overhead, $\Delta = +0.2$~pp, n.s.) to $0.928$ ($K = 6$) and $0.814$ ($K = 30$) as $K$ platforms serve as non-sensing relays, while central relay jam time falls from $95.6\%$ ($K = 1$) to $71.4\%$ ($K = 6$) and $27.3\%$ ($K = 30$). Moving the jammer to far corner $(80, 80)$ cuts reachable-member relay jam time to $0.9\%$ at $K = 1$ ($6.7\%$ at $K = 6$, $20.1\%$ at $K = 30$), matching geometric separation from the theater center and yielding a monotonic decline from $0.956$ ($K = 1$) to $0.926$ ($K = 6$) and $0.704$ ($K = 30$). Drawing jammer centers uniformly at random in $[15, 85]^2$ per trial aligns $K = 1$ relay jam time ($45.9\%$) closely with the geometric disk area fraction ($\pi \cdot 25^2 / 70^2 = 40.1\%$) and reduces relay jam exposure monotonically with $K$ ($33.5\%$ at $K = 6$, $25.1\%$ at $K = 30$), lifting in-jam coverage from $0.800$ ($K = 1$) to $0.832$ ($K = 6$) while post-attack coverage declines slightly from $0.911$ ($K = 1$) to $0.901$ ($K = 6$) and $0.697$ ($K = 30$). (If a relay instead tracks the centroid of \emph{all} members including jammed vehicles, unjammed vehicles dispatched toward in-jam targets accumulate inside the jam disk and pull the $K = 1$ relay centroid into off-center jammers for $9.9\%$ corner and $66.4\%$ random jam time.)
    \item \textbf{Extended $(N/M) \times \alpha$ grid and broad optimum under contested OTH:} Across $(N/M \in \{1.5, 2.0, 3.0\}) \times (\alpha \in \{0.04, 0.08, 0.12\})$ tested over $K \in \{1, 2, 3, 6, 10, 15, 20, 30\}$ at $p_{\mathrm{meta}} = 1.0$, \textbf{$K^* = 1$ in all six cells with $N/M \le 2.0$}. At high sensor surplus ($N/M = 3.0, M = 20$, where $K \le M = 20$), $K^* = 20$ at $\alpha \in \{0.04, 0.08\}$ ($0.909$ and $0.883$ vs.\ $0.841$ at $K = 1$) and shifts to an interior peak at \textbf{$K^* = 6$ ($0.860$ vs.\ $0.841$ at $K = 1$ and $0.765$ at $K = 20$)} when contention reaches $\alpha = 0.12$. Crucially, as OTH reception $p_{\mathrm{meta}}$ degrades (Figure~\ref{fig:e7}b, zero local overhead), SoS ($K = 6$) exceeds SS + FO by $+7.41$~[$+4.67$, $+10.15$]~pp at $p_{\mathrm{meta}} = 0.25$ ($p_{\mathrm{Holm}} = 6.6 \times 10^{-5}$), $+13.68$~[$+10.18$, $+17.17$]~pp at $p_{\mathrm{meta}} = 0.10$ ($p_{\mathrm{Holm}} = 1.5 \times 10^{-8}$), and $+24.12$~[$+22.36$, $+25.88$]~pp at $p_{\mathrm{meta}} = 0.00$ ($0.829$ vs.\ $0.587$, $p_{\mathrm{Holm}} = 1.3 \times 10^{-29}$). Combining relay + contention ($\alpha = 0.08, N/M = 2$) with contested OTH polling ($p_{\mathrm{meta}} = 0.10$) produces a \textbf{broad interior optimum across $K \in [3, 15]$} ($0.807\text{--}0.822$), with $K = 6$ ($0.822$~[0.809, 0.834]) beating both $K = 1$ ($0.723$, $+9.88$~[$+6.80$, $+12.96$]~pp, $p_{\mathrm{Holm}} = 2.1 \times 10^{-6}$) and $K = 30$ ($0.726$, $+9.58$~[$+7.88$, $+11.29$]~pp, $p_{\mathrm{Holm}} = 1.8 \times 10^{-13}$).
\end{itemize}

\subsection{Experiment 8: Dynamic Spatial Re-Clustering vs.\ Centralized Failover}
\label{sec:exp8}

Experiment~8 compares destruction-only SS / SS + FO ($K = 1$), heartbeat-timeout SS + HB-FO ($K = 1$), static SoS ($K = 6$), and dynamic re-clustering SoS-Dyn ($K = 6$) \cite{xiang2024dynamic} across $r_{\mathrm{jam}} \in \{0, 10, 20, 30, 40, 50\}$~km under southern-strip launch, alongside a diagnostic \textbf{SoS + HB-FO} ($K = 6$) ablation at $r_{\mathrm{jam}} \in \{30, 40\}$~km.

\begin{figure}[t!]
    \centering
    \includegraphics[width=0.98\textwidth]{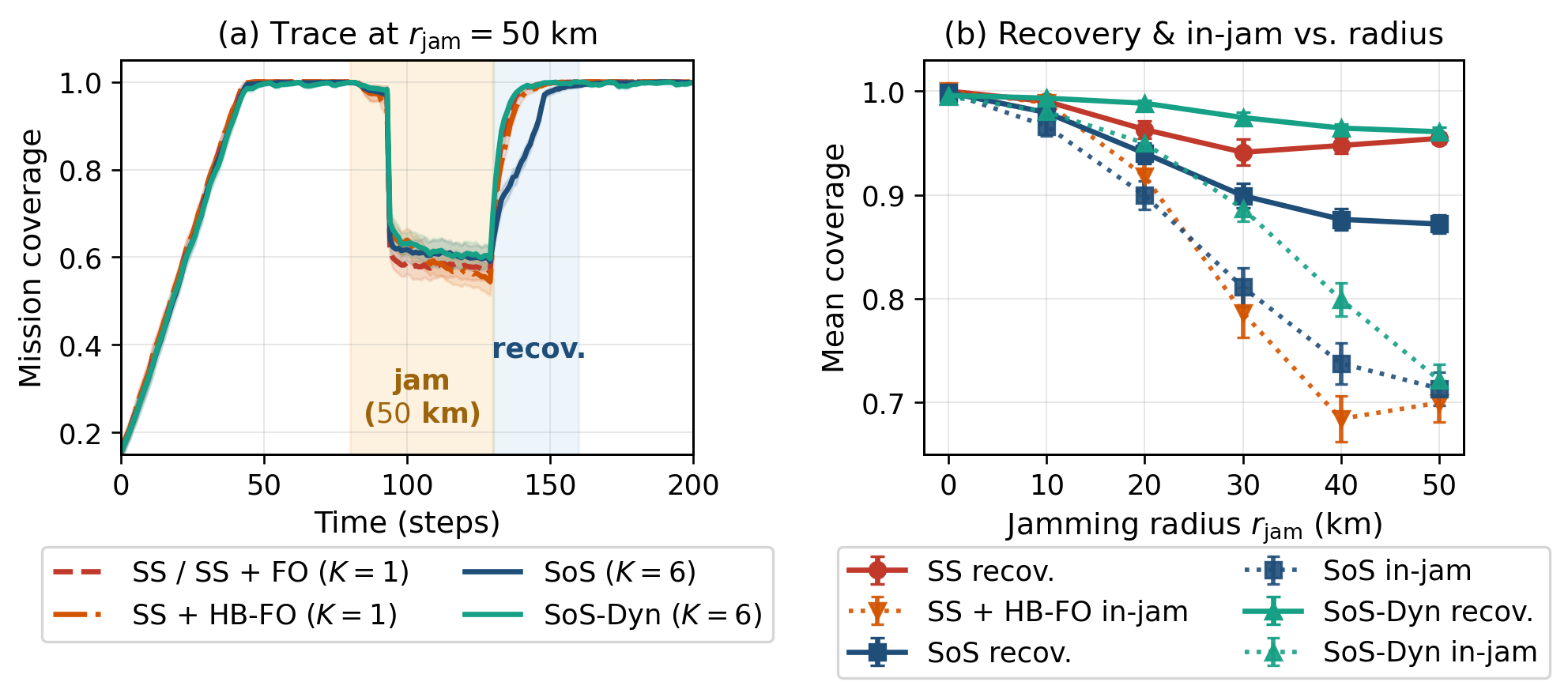}
    \caption{Dynamic spatial re-clustering eliminates static-sector post-jam recovery lag and outperforms both destruction-only and heartbeat-timeout centralized failover during $30\text{--}40$~km jamming. (a)~Full trace $t \in [0, 200)$ at $r_{\mathrm{jam}} = 50$~km (mean $\pm 95\%$~CI). (b)~30-step recovery (solid) and in-jam (dotted) coverage ($\pm 95\%$~CI) across jam radii.}
    \label{fig:e8}
\end{figure}

Figure~\ref{fig:e8} shows that periodic re-clustering trades a small steady-state handoff transit dip for large disruption gains over both static federation and centralized heartbeat failover. Prior to jamming ($t \in [50, 80)$), SoS-Dyn averages $0.995$ versus $0.998$ for static SoS ($\Delta = -0.34$~[$-0.65$, $-0.04$]~pp, $p_{\mathrm{unadj}} = 0.028$) and $1.000$ for SS ($\Delta = -0.53$~pp; at $r_{\mathrm{jam}} = 0$ over $[130, 160)$, $\Delta(\text{SoS-Dyn} - \text{SoS}) = -0.27$~[$-0.53$, $0.00$]~pp across $247.0$~[241.2, 252.8] cumulative handoffs). During jamming at $r_{\mathrm{jam}} = 30$~km, keeping sub-swarms co-located with moving target clusters lifts SoS-Dyn in-jam coverage to $0.887$~[0.875, 0.899], outperforming static SoS ($0.811$~[0.792, 0.830], $+7.58$~[$+5.51$, $+9.64$]~pp, $p_{\mathrm{Holm}} = 7.8 \times 10^{-8}$), destruction-only SS / SS + FO ($0.750$~[0.727, 0.773], $+13.69$~[$+11.36$, $+16.02$]~pp, $p_{\mathrm{Holm}} = 3.8 \times 10^{-14}$), and \textbf{SS + HB-FO} ($0.786$~[0.763, 0.810], $+10.04$~[$+7.58$, $+12.50$]~pp, $p_{\mathrm{Holm}} = 4.8 \times 10^{-9}$), while also leading SS + HB-FO by $+11.50$~[$+9.47$, $+13.54$]~pp at $r_{\mathrm{jam}} = 40$~km ($0.799$~[0.783, 0.815] vs.\ $0.684$~[0.662, 0.706], $p_{\mathrm{Holm}} = 1.6 \times 10^{-13}$, $259.9$~[253.4, 266.4] handoffs) and beating both static SoS ($0.899$~[0.887, 0.911]) and SS ($0.941$~[0.928, 0.954]) during 30-step recovery at $30$~km ($0.975$~[0.970, 0.980]; $+3.35$~pp over SS, $p_{\mathrm{Holm}} = 3.1 \times 10^{-4}$). In the diagnostic \textbf{SoS + HB-FO} ($K = 6$) ablation (static sectors with heartbeat promotion), in-jam coverage rises partway to $0.844$~[0.825, 0.862] at $30$~km ($5.58$~[4.90, 6.26] promotions, $+3.27$~[$+2.01$, $+4.54$]~pp over static SoS, closing $43\%$ of the $+7.58$~pp gap to SoS-Dyn) and $0.768$~[0.750, 0.785] at $40$~km ($6.26$~[5.72, 6.80] promotions, $+3.00$~[$+1.63$, $+4.37$]~pp over static SoS's $0.738$~[0.718, 0.758], closing $49\%$ of the $+6.15$~pp gap), while post-jam recovery stays unchanged near static SoS ($0.905$~[0.891, 0.919] vs.\ $0.899$ at $30$~km; $0.873$~[0.862, 0.883] vs.\ $0.876$~[0.866, 0.887] at $40$~km), showing that within-sector heartbeat promotion accounts for roughly half of SoS-Dyn's in-jam edge whereas spatial re-clustering drives the remainder and virtually all recovery gains. At $r_{\mathrm{jam}} = 50$~km, SoS-Dyn raises 30-step recovery from $0.872$~[0.863, 0.881] (static SoS) to $0.961$~[0.957, 0.965], a $+8.89$~[$+8.07$, $+9.72$]~pp gain ($p_{\mathrm{Holm}} = 5.9 \times 10^{-25}$, $258.9$~[252.0, 265.9] handoffs) that does not differ significantly from SS after multiplicity correction ($0.954$; $\Delta = +0.64$~[$+0.21$, $+1.08$]~pp, $p_{\mathrm{unadj}} = 4.5 \times 10^{-3}$, $p_{\mathrm{Holm}} = 0.13$, n.s.).

\subsection{Experiment 9: Randomized Multi-Class Exploits and Fleet-Scale Analysis}
\label{sec:exp9}

Experiment~9(a) draws $c \in \{0, 1, 2, 3, 4, 5\}$ compromised classes uniformly at random per trial ($V = 6$) at $t_{\mathrm{exploit}} = 80$. Experiment~9(b) evaluates dispersed-launch constant-density scaling across $(N, M) \in \{(20, 10), (60, 30), (120, 60), (240, 120)\}$ ($A = 100\sqrt{N/60}$~km, $r_{\mathrm{jam}} = 25\sqrt{N/60}$~km), comparing SS, destruction-only SS + FO, heartbeat-timeout SS + HB-FO, index-assigned static SoS ($K = 6$, plus scaled $K = N/10$ at $N = 240$), location-assigned static SoS-Loc ($K = 6$), and dynamic SoS-Dyn ($K = 6$).

\begin{figure}[t!]
    \centering
    \includegraphics[width=0.98\textwidth]{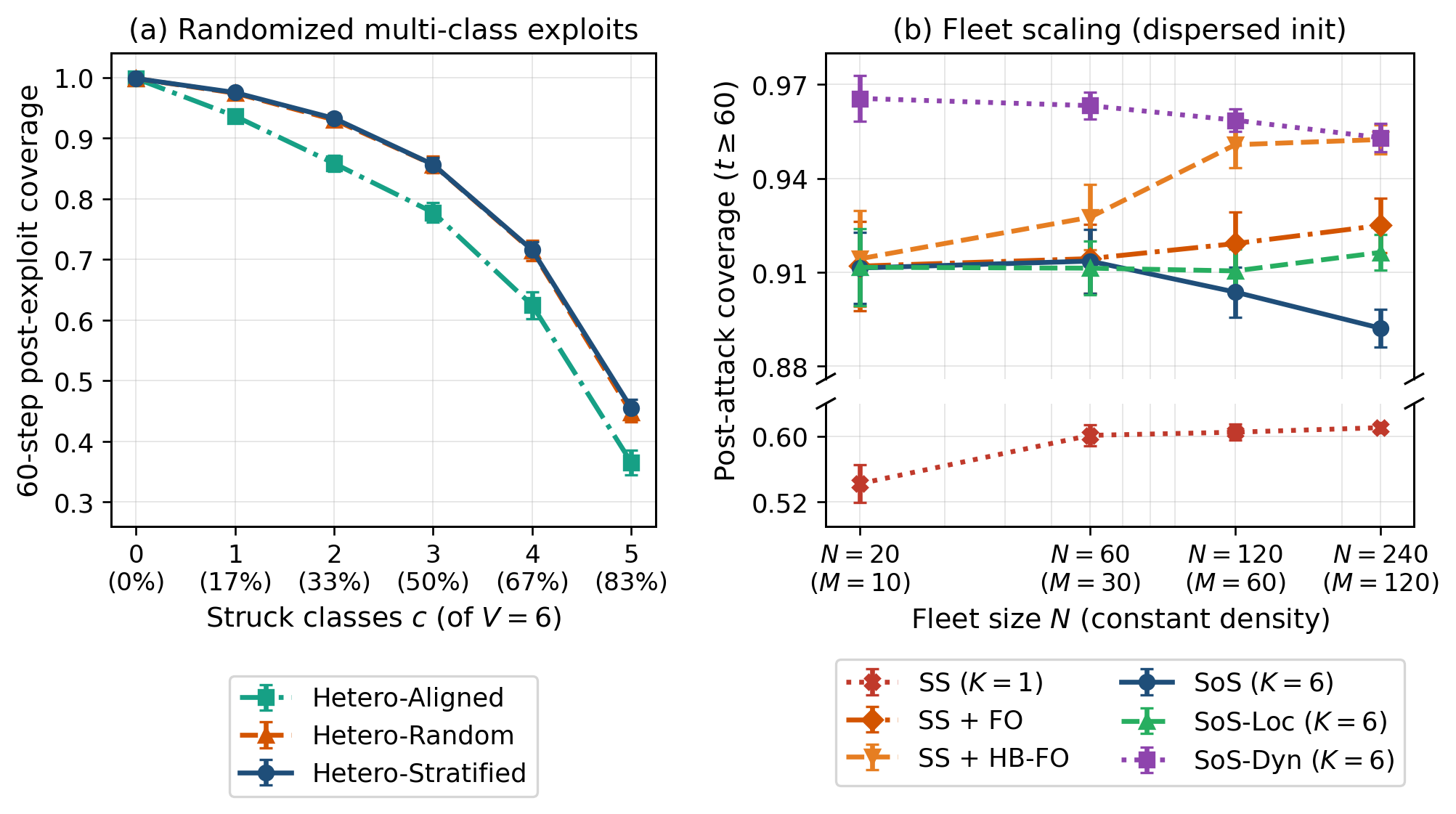}
    \caption{Randomized multi-class exploits and constant-density fleet scaling. (a)~60-step post-exploit coverage ($\pm 95\%$~CI) versus struck class count $c \in \{0,\dots,5\}$ (of $V = 6$): intra-swarm mixing (Stratified and Random) outperforms sector alignment across all $c \ge 1$, peaking at $c = 4$ ($+9.10$~pp). (b)~Dispersed-launch fleet scaling across $N \in \{20, 60, 120, 240\}$ (broken y-axis separates the $[0.88, 0.98]$ repaired/federated band from un-repaired SS).}
    \label{fig:e9}
\end{figure}

In Figure~\ref{fig:e9}(a), \textbf{Hetero-Stratified} substantially outperforms \textbf{Hetero-Aligned} across all struck class counts $c$ (of $V = 6$): $+3.89$~pp at $c = 1$, $+7.43$~pp at $c = 2$, $+7.91$~[$+6.57$, $+9.25$]~pp at $c = 3$ ($0.857$ vs.\ $0.778$, $p_{\mathrm{Holm}} = 3.3 \times 10^{-14}$), peaking at $+9.10$~[$+7.03$, $+11.17$]~pp at $c = 4$ ($0.716$ vs.\ $0.625$, $p_{\mathrm{Holm}} = 5.7 \times 10^{-10}$), and narrowing slightly to $+8.98$~pp at $c = 5$ ($0.455$ vs.\ $0.366$). Once failed class sets are drawn uniformly at random under exact vehicle-ID CRN alignment, \textbf{Hetero-Stratified} and \textbf{Hetero-Random} achieve statistically indistinguishable mean coverage across $c \in \{1,\dots,5\}$ ($\Delta = +0.02$ to $+0.76$~pp, $p_{\mathrm{unadj}} \ge 0.31$, $p_{\mathrm{Holm}} = 1.00$; formally equivalent within $\pm 2.0$~pp across $c = 1\text{--}4$, paired TOST $p_{\mathrm{TOST}} \le 0.021$, with $p_{\mathrm{TOST}} = 0.053$ at $c = 5$), showing that intra-swarm mixing itself captures the expected-coverage gain over sector alignment while deterministic stratification guarantees distinct initial sub-coordinators.

Figure~\ref{fig:e9}(b) decomposes repair, initial spatial assignment, and dynamic re-clustering across fleet scales under dispersed launch:
\begin{itemize}[leftmargin=*, itemsep=2pt, topsep=2pt]
    \item \textbf{Repair robustness and initial assignment vs.\ static-sector boundaries:} Against un-repaired \textbf{SS}, index-assigned static SoS ($K = 6$) maintains $+36.93$, $+31.26$, $+29.88$, and $+28.17$~pp post-attack gains across $N = 20, 60, 120, 240$ (all $p_{\mathrm{Holm}} \le 1.2 \times 10^{-30}$). Against destruction-only \textbf{SS + FO}, index-assigned SoS ($K = 6$) matches post-attack at $N = 20$ ($-0.06$~pp; $+4.72$~[$+1.71$, $+7.73$]~pp in-jam, $p_{\mathrm{unadj}} = 2.7 \times 10^{-3}, p_{\mathrm{Holm}} = 0.082$, n.s.) and $N = 60$ ($-0.08$~pp; $+2.68$~pp in-jam, $p_{\mathrm{unadj}} = 0.022, p_{\mathrm{Holm}} = 0.58$, n.s.), shows a non-significant $-1.55$~[$-2.62$, $-0.48$]~pp dip after Holm adjustment at $N = 120$ ($p_{\mathrm{unadj}} = 5.6 \times 10^{-3}, p_{\mathrm{Holm}} = 0.16$, n.s.), and significantly trails at $N = 240$ by $-3.28$~[$-4.15$, $-2.41$]~pp post-attack ($0.892$ vs.\ $0.925$, $p_{\mathrm{Holm}} = 4.0 \times 10^{-8}$; $-2.93$~pp in-jam, $p_{\mathrm{unadj}} = 0.026, p_{\mathrm{Holm}} = 0.65$, n.s.). Whereas index-assigned $K = N/10$ ($K = 24$ at $N = 240$) restores in-jam parity ($+0.10$~pp) but leaves pre-strike coverage depressed ($0.933$, post-attack $-3.03$~pp, $p_{\mathrm{Holm}} = 1.4 \times 10^{-8}$), \textbf{SoS-Loc ($K = 6$)} raises $N = 240$ pre-strike coverage from $0.973$ to $0.997$, lifting post-attack coverage by $+2.42$~[$+1.75$, $+3.09$]~pp ($p_{\mathrm{Holm}} = 1.0 \times 10^{-7}$) to $0.916$ ($\Delta(\text{SoS-Loc} - \text{SS+FO}) = -0.86$~[$-1.78$, $+0.05$]~pp, $p_{\mathrm{unadj}} = 0.065, p_{\mathrm{Holm}} = 1.00$, n.s.) and in-jam coverage to $0.844$ ($+1.47$~pp over SS + FO). Replacing index assignment with nearest-sector initialization thus eliminates $74\%$ of the $N = 240$ post-attack deficit, showing that most of that gap arises from initial index-assignment mismatch while the smaller residual difference (and the further gain of SoS-Dyn) reflects fixed equal-quota sector boundaries under unequal cluster sizes, attrition, and ongoing target motion.
    \item \textbf{SoS-Dyn ($K = 6$) vs.\ SS + FO and SS + HB-FO across scales:} Across $N = 20, 60, 120, 240$, \textbf{SoS-Dyn ($K = 6$)} achieves $0.966$, $0.963$, $0.959$, and $0.953$ post-attack coverage ($0.916, 0.922, 0.917, 0.908$ in-jam), outperforming \textbf{SS + FO} at every scale by $+5.36$, $+4.89$, $+3.94$, and $+2.80$~[$+1.92$, $+3.69$]~pp post-attack (all $p_{\mathrm{Holm}} \le 2.7 \times 10^{-6}$; $+7.82$ to $+12.70$~pp in-jam). Against centralized \textbf{SS + HB-FO} under ideal OTH polling ($p_{\mathrm{meta}} = 1.0$, achieving $0.914, 0.928, 0.951, 0.952$ post-attack and $0.800, 0.859, 0.909, 0.917$ in-jam across $N = 20, 60, 120, 240$), SoS-Dyn leads significantly at $N = 20$ ($+5.12$~[$+3.90$, $+6.34$]~pp post-attack, $p_{\mathrm{Holm}} = 2.3 \times 10^{-9}$; $+11.54$~pp in-jam) and $N = 60$ ($+3.57$~[$+2.62$, $+4.51$]~pp post-attack, $p_{\mathrm{Holm}} = 3.9 \times 10^{-8}$; $+6.33$~pp in-jam), edges slightly at $N = 120$ ($+0.78$~pp, $p_{\mathrm{unadj}} = 0.041, p_{\mathrm{Holm}} = 0.94$, n.s.), and converges to statistical parity at $N = 240$ ($+0.06$~[$-0.52$, $+0.63$]~pp post-attack, $p_{\mathrm{Holm}} = 1.00$; $-0.96$~pp in-jam, n.s.). Although the jammed area fraction $\pi r_{\mathrm{jam}}^2 / A^2 = 19.6\%$ is constant across $N$, wider theater dimensions relative to fixed UAV speed ($2.0$~km/step) and $50$-step jam duration lengthen transit into the jam disk, reducing heartbeat promotions from $2.30$~[2.01, 2.59] ($N = 20$) to $1.92$~[1.71, 2.13] ($N = 240$) while preserving sector-free fleet-wide matching across the unjammed $80.4\%$ exterior.
\end{itemize}

\subsection{Experiment 10: Sensitivity to Target-Track Feed and Onboard Autonomy}
\label{sec:exp10}

Experiment~10 evaluates a $2 \times 2$ factorial relaxation of external oracle target tracks and waypoint-only airframe dependence under E5's combined-stress profile (southern-strip launch, $N = 60$), supplemented by targeted robustness checks of dynamic re-clustering (SoS-Dyn $K = 6$) against SS + FO and SS + HB-FO under last-sensed tracks and contested OTH polling ($p_{\mathrm{meta}} = 0.10$).

\begin{figure}[t!]
    \centering
    \includegraphics[width=0.98\textwidth]{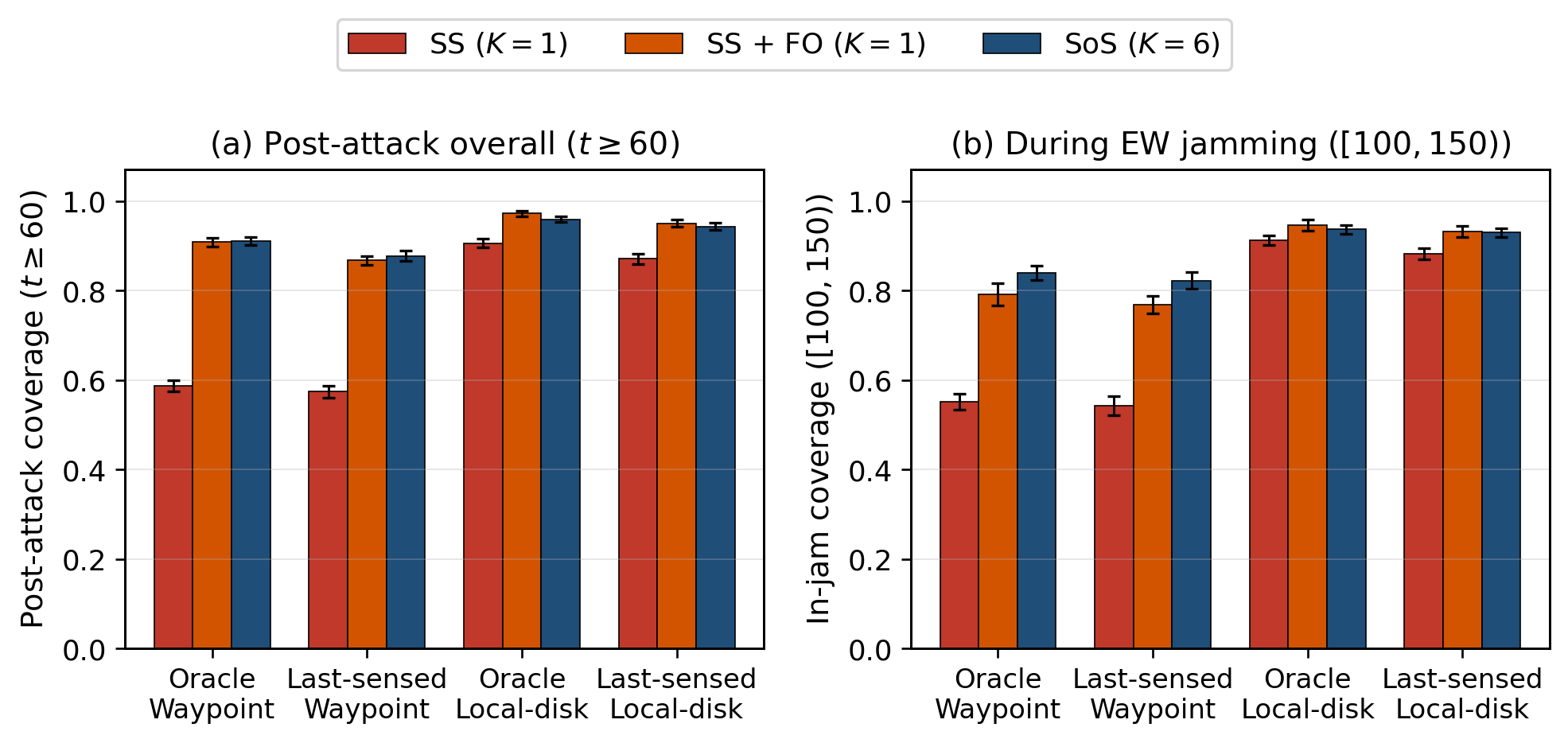}
    \caption{Factorial sensitivity ($2 \times 2$, zero y-axis baseline) relaxing external oracle target tracks and waypoint-only airframe dependence under combined disruptions (mean $\pm 95\%$~CI). (a)~Overall post-attack coverage ($t \ge 60$). (b)~In-jam coverage ($t \in [100, 150)$).}
    \label{fig:e10}
\end{figure}

\begin{table}[!htbp]
\centering\footnotesize
\setlength{\tabcolsep}{4pt}
\renewcommand{\arraystretch}{0.95}
\setlength{\aboverulesep}{0.35ex}
\setlength{\belowrulesep}{0.35ex}
\caption{Summary of extension and sensitivity metrics across Experiments 6--10 ($n = 50$ CRN-paired trials/cell, 95\% Student-$t$ CIs). Bold $\bm{\Delta}$ rows denote statistically significant differences after family-wise Holm--Bonferroni adjustment ($p_{\mathrm{Holm}} < 0.05$, $m = 82$); unbolded $\Delta$ rows have $p_{\mathrm{Holm}} \ge 0.05$.}
\label{tab:summary_exp}
\begin{tabularx}{0.92\textwidth}{@{}>{\RaggedRight\arraybackslash}X >{\RaggedRight\arraybackslash}p{1.38in} r l@{}}
\toprule
\textbf{Experiment / Metric} & \textbf{Condition} & \textbf{Mean} & \textbf{95\% CI} \\
\midrule
\multicolumn{4}{@{}p{0.92\textwidth}@{}}{\textit{E6: Escape-time collapse ($\tau_{\mathrm{escape}} \approx 13.3$ at $R{=}10, v{=}0.70$) \& multi-leader strikes ($K = 6$)}} \\
\hspace*{0.8em}SoS min ($m{=}3$, pre-cliff $L{=}14$)    & $L/\tau_{\mathrm{escape}} = 1.05$ & 0.961 & [0.952, 0.971] \\
\hspace*{0.8em}SoS min ($m{=}3$, post-cliff $L{=}15$)   & $L/\tau_{\mathrm{escape}} = 1.13$ & 0.813 & [0.792, 0.834] \\
\textbf{\hspace*{0.8em}$\bm{\Delta}$ SoS $-$ (SS + FO) min}  & \textbf{$m{=}1$, slow $L{=}30$} & $\boldsymbol{+0.409}$ & $\boldsymbol{[+0.381,\,+0.436]}$ \\
\textbf{\hspace*{0.8em}$\bm{\Delta}$ SoS $-$ (SS + FO) mean} & \textbf{$m{=}1$, slow $L{=}30$} & $\boldsymbol{+0.112}$ & $\boldsymbol{[+0.103,\,+0.120]}$ \\
\midrule
\multicolumn{4}{@{}p{0.92\textwidth}@{}}{\textit{E7: Coordination overhead ($\alpha = 0.08$, reachable relays, failover at all $K \ge 1$) \& contested OTH}} \\
\textbf{\hspace*{0.8em}$\bm{\Delta}\;K{=}6 - K{=}1$ (relay+cont.)}  & \textbf{ideal OTH ($p_{\mathrm{meta}}{=}1$)} & $\boldsymbol{-0.020}$ & $\boldsymbol{[-0.029,\,-0.010]}$ \\
\textbf{\hspace*{0.8em}$\bm{\Delta}\;K{=}6 - K{=}30$ (relay+cont.)} & \textbf{ideal OTH ($p_{\mathrm{meta}}{=}1$)} & $\boldsymbol{+0.166}$ & $\boldsymbol{[+0.151,\,+0.180]}$ \\
\textbf{\hspace*{0.8em}$\bm{\Delta}$ SoS($K{=}6$) $-$ (SS + FO)} & \textbf{relay+cont., $p_{\mathrm{meta}}{=}0.10$} & $\boldsymbol{+0.099}$ & $\boldsymbol{[+0.068,\,+0.130]}$ \\
\textbf{\hspace*{0.8em}$\bm{\Delta}$ SoS($K{=}6$) $-$ (SS + FO)} & \textbf{zero-ovh., $p_{\mathrm{meta}}{=}0$} & $\boldsymbol{+0.241}$ & $\boldsymbol{[+0.224,\,+0.259]}$ \\
\midrule
\multicolumn{4}{@{}p{0.92\textwidth}@{}}{\textit{E8: Dynamic spatial re-clustering (SoS-Dyn) vs.\ static SoS, SS, \& SS + HB-FO}} \\
\textbf{\hspace*{0.8em}$\bm{\Delta}$ SoS-Dyn $-$ (SS + HB-FO)} & \textbf{in-jam ($r_{\mathrm{jam}}{=}30$~km)} & $\boldsymbol{+0.100}$ & $\boldsymbol{[+0.076,\,+0.125]}$ \\
\textbf{\hspace*{0.8em}$\bm{\Delta}$ SoS-Dyn $-$ SoS}          & \textbf{recov.\ ($r_{\mathrm{jam}}{=}50$~km)} & $\boldsymbol{+0.089}$ & $\boldsymbol{[+0.081,\,+0.097]}$ \\
\hspace*{0.8em}$\Delta$ SoS-Dyn $-$ SS                         & recov.\ ($r_{\mathrm{jam}}{=}50$~km) & $+0.006$ & [$+0.002$, $+0.011$] \\
\midrule
\multicolumn{4}{@{}p{0.92\textwidth}@{}}{\textit{E9: Randomized multi-class exploits ($V = 6$) \& dispersed-init fleet scaling}} \\
\textbf{\hspace*{0.8em}$\bm{\Delta}$ Stratified $-$ Aligned}   & \textbf{random $c = 4$ of $6$ (peak)} & $\boldsymbol{+0.091}$ & $\boldsymbol{[+0.070,\,+0.112]}$ \\
\hspace*{0.8em}$\Delta$ Stratified $-$ Random                  & random $c = 4$ of $6$    & $+0.002$ & [$-0.016$, $+0.019$] \\
\hspace*{0.8em}$\Delta$ SoS($K{=}6$) $-$ (SS + FO)             & $N{=}120$ post-attack     & $-0.016$ & [$-0.026$, $-0.005$] \\
\textbf{\hspace*{0.8em}$\bm{\Delta}$ SoS($K{=}6$) $-$ (SS + FO)} & \textbf{$N{=}240$ post-attack} & $\boldsymbol{-0.033}$ & $\boldsymbol{[-0.042,\,-0.024]}$ \\
\textbf{\hspace*{0.8em}$\bm{\Delta}$ SoS-Loc($K{=}6$) $-$ SoS($K{=}6$)} & \textbf{$N{=}240$ post-attack} & $\boldsymbol{+0.024}$ & $\boldsymbol{[+0.017,\,+0.031]}$ \\
\textbf{\hspace*{0.8em}$\bm{\Delta}$ SoS-Dyn($K{=}6$) $-$ (SS + FO)} & \textbf{$N{=}240$ post-attack} & $\boldsymbol{+0.028}$ & $\boldsymbol{[+0.019,\,+0.037]}$ \\
\hspace*{0.8em}$\Delta$ SoS-Dyn($K{=}6$) $-$ (SS + HB-FO)      & $N{=}240$ post-attack     & $+0.001$ & [$-0.005$, $+0.006$] \\
\midrule
\multicolumn{4}{@{}p{0.92\textwidth}@{}}{\textit{E10: $2 \times 2$ track-feed and onboard local-autonomy sensitivity ($N = 60$)}} \\
\textbf{\hspace*{0.8em}$\bm{\Delta}$ SoS($K{=}6$) $-$ (SS + FO)} & \textbf{last-sensed + wp (jam)} & $\boldsymbol{+0.054}$ & $\boldsymbol{[+0.034,\,+0.075]}$ \\
\textbf{\hspace*{0.8em}$\bm{\Delta}$ SoS-Dyn($K{=}6$) $-$ (SS + HB-FO)} & \textbf{last-sensed + wp (post)} & $\boldsymbol{+0.052}$ & $\boldsymbol{[+0.041,\,+0.063]}$ \\
\textbf{\hspace*{0.8em}$\bm{\Delta}$ SoS($K{=}6$) $-$ (SS + FO)} & \textbf{oracle + disk (post)} & $\boldsymbol{-0.013}$ & $\boldsymbol{[-0.021,\,-0.005]}$ \\
\hspace*{0.8em}$\Delta$ SoS($K{=}6$) $-$ (SS + FO)             & oracle + disk (jam)      & $-0.009$ & [$-0.024$, $+0.006$] \\
\textbf{\hspace*{0.8em}$\bm{\Delta}$ SoS($K{=}6$) $-$ SS}      & \textbf{last-sensed + disk (post)} & $\boldsymbol{+0.073}$ & $\boldsymbol{[+0.063,\,+0.082]}$ \\
\hspace*{0.8em}$\Delta$ SoS($K{=}6$) $-$ (SS + FO)             & last-sensed + disk (jam)  & $-0.002$ & [$-0.018$, $+0.013$] \\
\bottomrule
\end{tabularx}
\end{table}

Figure~\ref{fig:e10} and Table~\ref{tab:summary_exp} separate track-feed robustness from the onboard-autonomy scope boundary:
\begin{enumerate}[leftmargin=*, itemsep=2pt, topsep=2pt]
    \item \textbf{Findings hold under last-sensed target tracks and contested OTH polling, including for dynamic re-clustering:} Replacing true target positions with last-sensed positions trims post-attack coverage by $3.3\text{--}4.1$~pp ($0.910 \to 0.877$ for SoS; $0.908 \to 0.867$ for SS + FO), while preserving both static SoS's $+30.30$~[$+28.61$, $+31.98$]~pp post-attack gain over un-repaired SS ($p_{\mathrm{Holm}} = 3.8 \times 10^{-35}$) and its $+5.41$~[$+3.36$, $+7.46$]~pp in-jam advantage over destruction-only SS + FO ($0.823$ vs.\ $0.769$, $p_{\mathrm{Holm}} = 9.9 \times 10^{-5}$). Moreover, under last-sensed tracks with waypoint-only airframes, \textbf{SoS-Dyn ($K = 6$)} reaches $0.931$ post-attack ($0.890$ in-jam), outperforming both SS + FO ($+6.42$~[$+5.49$, $+7.34$]~pp post-attack, $p_{\mathrm{Holm}} = 7.0 \times 10^{-17}$) and \textbf{SS + HB-FO} ($0.879$ post-attack, $0.816$ in-jam; $+5.23$~[$+4.13$, $+6.33$]~pp post-attack, $p_{\mathrm{Holm}} = 5.1 \times 10^{-11}$; $+7.39$~pp in-jam). Under contested OTH polling ($p_{\mathrm{meta}} = 0.10$), centralized SS + HB-FO drops alongside SS + FO ($0.728$ vs.\ $0.725$ post-attack), whereas SoS-Dyn retains $0.885$ ($+15.68$~[$+12.09$, $+19.28$]~pp over SS + HB-FO, $p_{\mathrm{Holm}} = 7.3 \times 10^{-10}$).
    \item \textbf{Onboard local-disk tracking narrows the un-repaired SS gap and equalizes or slightly favors SS + FO over static SoS:} When silenced vehicles autonomously track targets inside their $10$~km sensor disk, un-repaired SS rises from $0.587$ to $0.906$ (oracle) and from $0.574$ to $0.871$ (last-sensed), leaving a smaller $+5.28$~pp (oracle, $p_{\mathrm{Holm}} = 8.1 \times 10^{-12}$) to $+7.25$~[$+6.26$, $+8.24$]~pp (last-sensed, $0.944$ vs.\ $0.871$, $p_{\mathrm{Holm}} = 8.3 \times 10^{-18}$) advantage for SoS due to attrition-orphaned targets requiring active C2 re-allocation. Against \textbf{SS + FO}, however, onboard local-disk tracking completely removes SoS's in-jam advantage ($-0.92$~[$-2.44$, $+0.60$]~pp oracle; $-0.23$~[$-1.75$, $+1.29$]~pp last-sensed, both $p_{\mathrm{Holm}} = 1.00$, n.s.), with SS + FO leading overall post-attack under oracle tracks ($0.972$ vs.\ $0.959$, $\Delta = -1.34$~[$-2.14$, $-0.54$]~pp, $p_{\mathrm{Holm}} = 0.047$) and matching under last-sensed tracks ($0.950$ vs.\ $0.944$, $\Delta = -0.68$~pp, $p_{\mathrm{Holm}} = 1.00$, n.s.).
\end{enumerate}

\FloatBarrier

\section{Discussion}
\label{sec:discussion}

Experiments~1--10 answer \textbf{RQ1--RQ3} with explicit operational boundary conditions. For \textbf{RQ1}, centralized failover suffices for isolated leader loss under fast, reliable OTH polling ($L \le \tau_{\mathrm{escape}}$ and $p_{\mathrm{meta}} = 1$), matches or slightly leads static SoS during EW jamming whenever vehicles possess onboard local-disk tracking (E10), shows no Holm-significant in-jam difference across dispersed deployments ($N = 20\text{--}240$, with $-2.93$~pp in-jam, $p_{\mathrm{Holm}} = 0.65$, and a $3.28$~pp overall post-attack SS + FO lead over index-assigned SoS at $N = 240$, E9b), and with heartbeat-timeout promotion (SS + HB-FO) edges or matches static SoS across $r_{\mathrm{jam}} \le 30$~km (E2, E5) and matches SoS-Dyn at $N = 240$ under ideal OTH links (E9b). Spatial C2 partitioning ($K > 1$) provides decisive fault-domain containment \cite{krishnaswamy2022blastshield} when supervisory repair lags behind target escape ($+11.18$~pp mean, $+40.87$~pp min coverage at $L = 30$, E6), when OTH links degrade or sever ($+7.41$ to $+24.12$~pp for $p_{\mathrm{meta}} \le 0.25$, E7b, E10), during wide-area southern-ingress jamming that thrashes non-relay heartbeat failover ($+5.35$~pp static at $40$~km, E2; $+10.04$ to $+11.50$~pp dynamic at $30\text{--}40$~km, E8), and across all fleet scales relative to SS + FO (as well as relative to SS + HB-FO at $N \le 60$, under last-sensed tracks, or under contested OTH links) when paired with dynamic spatial re-clustering (E8, E9b, E10). For \textbf{RQ2}, relay and spectrum costs collapse $K = 30$ ($-16.58$~pp), yielding $K^* = 1$ for $N/M \le 2$ under ideal OTH links and a broad interior optimum across $K \in [3, 15]$ under contested OTH links ($p_{\mathrm{meta}} = 0.10$). For \textbf{RQ3}, intra-swarm vulnerability mixing outperforms sector-aligned diversity by $+3.89$ to $+9.10$~pp across randomized multi-class exploits. Five scoped guidelines follow:

\begin{enumerate}[leftmargin=*, itemsep=3pt, topsep=3pt]
    \item \textbf{Partition C2 when supervisory links are slow or contested, or when waypoint-only fleets face wide-area jamming; use centralized failover when vehicles track locally and OTH links are reliable.} When airframes carry onboard local-disk tracking and OTH polling is fast and reliable, SS + FO matches or slightly exceeds static SoS even under jamming (E10) without sector-boundary overhead, and SS + HB-FO also suffices against narrow-to-moderate jamming ($r_{\mathrm{jam}} \le 30$~km) under ideal OTH links (E2, E5). Static partitioning into $K > 1$ fault domains beats SS + FO under southern-ingress jamming across $r_{\mathrm{jam}} \in [25, 40]$~km ($+4.73$ to $+6.11$~pp) and beats non-relay SS + HB-FO once wide-area jamming induces leader thrashing ($r_{\mathrm{jam}} = 40$~km, $+5.35$~pp), as well as whenever OTH links risk latency ($L > \tau_{\mathrm{escape}}$) or packet loss ($p_{\mathrm{meta}} \le 0.25$).

    \item \textbf{Keep failover blackout below the target escape time and select $K$ conditionally on $N/M$, $\alpha$, and $p_{\mathrm{meta}}$.} Sizing supervisory polling below $\tau_{\mathrm{escape}} = \allowbreak (R - v_{\mathrm{target}})/\allowbreak v_{\mathrm{target}}$ prevents target escape during blackout; shrinking sensor footprint from $R = 10$~km to $R = 2$~km compresses $\tau_{\mathrm{escape}}$ from $13.3$ to $1.9$~steps, requiring proportionally faster failover. Under relay and contention costs with reliable OTH links, $K^* = 1$ across $N/M \le 2$ (with $K = 2$ within $0.3$~pp), whereas at high sensor surplus ($N/M = 3, M = 20$) $K^*$ sits at $M = 20$ for mild-to-moderate contention ($\alpha \le 0.08$) and shifts inward to $K^* = 6$ at $\alpha = 0.12$; under contested OTH links ($p_{\mathrm{meta}} = 0.10, N/M = 2$), planners can select flexibly within the broad $K \in [3, 15]$ plateau.

    \item \textbf{Assign dispersed sub-swarms spatially at launch and use dynamic re-clustering to counter static-sector drift.} Static $t = 0$ partitions suffer two distinct penalties: after southern ingress (E2), target random-walk diffusion over $130$~steps creates an $8.25$~pp post-jam recovery lag at $r_{\mathrm{jam}} = 50$~km; under dispersed large-scale launch ($N = 240$, E9b), index assignment ($\sigma_i(0) = i \bmod K$) causes a significant $3.28$~pp post-attack deficit against SS + FO (the $1.55$~pp dip at $N = 120$ is not significant after Holm adjustment). Nearest-sector launch initialization (SoS-Loc) eliminates $74\%$ of that $N = 240$ deficit ($+2.42$~pp), while periodic $k$-means re-clustering with target-proportional quotas (SoS-Dyn) eliminates ongoing sector mismatch as well ($+8.89$~pp recovery in E8; $+2.80$ to $+5.36$~pp over SS + FO across $N = 20\text{--}240$; $+3.57$ to $+5.12$~pp over SS + HB-FO at $N = 20\text{--}60$, $+5.23$~pp under last-sensed tracks, and $+15.68$~pp at $p_{\mathrm{meta}} = 0.10$, matching SS + HB-FO at $N = 240$ under ideal OTH links) at a steady-state cost of $\approx 13$ vehicle handoffs per poll ($247.0\text{--}259.9$ per $200$-step run across $r_{\mathrm{jam}} \in [0, 50]$~km at $N = 60$) and a $0.34\text{--}0.53$~pp pre-jam transit dip.

    \item \textbf{Mix vulnerability classes within sub-swarms rather than aligning them by sector, weighing multi-protocol integration costs.} Applying design diversity \cite{avizienis1985nversion, forrest1997building} across C2 boundaries shows that mixing shared autopilot, radio, or supply-chain classes within each sub-swarm (whether via random permutation or deterministic Latin stratification, Eq.~\ref{eq:strat_matrix}) beats sector-aligned diversity by $+7.91$ to $+9.10$~pp under $50\%\text{--}67\%$ randomized multi-class losses (E9a), with stratification additionally guaranteeing distinct initial sub-coordinators. Because mixed sub-swarms require multi-protocol coordinator middleware \cite{orchestrator} and broader spares logistics, planners should weigh integration overhead against common-mode threat likelihood.

    \item \textbf{Benchmark C2 architectures on closed-loop coverage alongside vehicle survivorship.} Under exact vehicle-ID CRN attrition (E5, E10), competing architectures finish with identical survivor counts in $44/50$ trials ($\approx 45.9\text{--}46.0$ UAVs) while diverging by $5.3$ to $38.7$~pp in target coverage depending on failover and onboard autonomy.
\end{enumerate}

\paragraph{Limitations and future work.}
In Experiment~7, dedicated airborne relay coordinators were evaluated with destruction-only failover; pairing reachable-member relays with heartbeat-timeout promotion is an important extension because promoting an unjammed ground sensor when a relay enters a jam bubble could shift the relay centroid out of localized denial at the cost of temporarily pulling an additional sensor off tracking duty. More broadly, future work should compare federated two-tier C2 directly against peer-to-peer auction protocols such as CBBA \cite{choi2009cbba} under matched bandwidth budgets; replace 2D constant-speed kinematics and circular jam disks with 3D terrain-masked signal-to-interference-plus-noise ratio (SINR) propagation, mobile jammers, and battery-constrained replanning \cite{notomista2022resilient, calvo2024heterogeneous, xiang2024dynamic}; evaluate evasive or coordinator-targeting adversaries \cite{zhou2019resilient, ma2023target}; and extend single-index vulnerability classes to multi-component dependency graphs.

\section{Conclusion}
\label{sec:conclusion}

Across ten CRN-paired simulation experiments controlled with 9{,}999-resample BCa bootstrap intervals, TOST equivalence tests, and 82-contrast Holm--Bonferroni adjustments, this study delineated where federated Swarm-of-Swarms C2 outperforms centralized Single Swarm control with leader failover. When supervisory links are fast and reliable and vehicles track targets locally within their sensor disks, SS + FO matches or slightly exceeds static SoS even under EW jamming, and SS + HB-FO also matches SoS-Dyn in large dispersed theaters ($N = 240$) under ideal OTH links. Spatial C2 partitioning provides substantial containment gains when supervisory repair exceeds the kinematic escape threshold $\tau_{\mathrm{escape}} = (R - v_{\mathrm{target}})/v_{\mathrm{target}}$ ($+11.18$~pp mean, $+40.87$~pp min coverage), when OTH links are degraded or severed ($+24.12$~pp at $p_{\mathrm{meta}} = 0$), during wide-area southern-ingress jamming ($r_{\mathrm{jam}} = 40$~km) that thrashes non-relay heartbeat failover or $25\text{--}40$~km jamming that silences waypoint-only SS + FO, and, when paired with periodic spatial re-clustering (SoS-Dyn), across all scales against SS + FO as well as against SS + HB-FO under $30\text{--}40$~km southern-ingress jamming, smaller dispersed scales ($N \le 60$), last-sensed tracks ($+5.23$~pp), and contested OTH links ($+15.68$~pp at $p_{\mathrm{meta}} = 0.10$). Under airborne relay and spectrum-contention costs, contested OTH links induce a broad optimum across $K \in [3, 15]$, while intra-swarm vulnerability mixing mitigates randomized multi-class exploits.

Future research should also extend this framework to human-supervised swarm operations, examining how sub-swarm count, multi-vendor mixing, and automated re-clustering frequency shape operator workload, situational awareness, and human-in-the-loop intervention.

\section*{Code and Data Availability}
The Python simulation core (\path{sim_core.py}), statistical and plotting utilities (\path{stats_style.py}), experiment drivers (\path{exp1_decap.py} through \path{exp10_assumptions.py}), architecture schematic script (\path{fig_architecture.py}), LaTeX validator (\path{validate_latex.py}), and master statistical audit (\path{compute_cis_v12.py} and \path{ci_results.txt}) were executed in Python~3.12.10 with NumPy~2.4.4, SciPy~1.17.1, and Matplotlib~3.10.8. The authors are yet to determine on the best method to release supporting materials. Until then, they can be made available to interested personnel on reasonable request. 

\section*{Funding}
This research received no external funding.

\section*{Competing Interests}
The authors declare no competing financial or non-financial interests.

\section*{Author Contributions}
\textbf{Abhishek Phadke:} Conceptualization, Methodology, Software, Formal Analysis, Investigation, Data Curation, Visualization, Writing -- Original Draft, Writing -- Review \& Editing. \textbf{Neelakshi Majumdar:} Methodology, Validation, Writing -- Review \& Editing.

\section*{AI Use Declaration}
Generative AI tools were used to assist with grammar, phrasing, structural refinement, and manuscript typesetting. All simulation models, numerical outputs, citations, and scientific claims were created and independently verified by the authors, who take full responsibility for the published material.

\begingroup
\sloppy
\bibliographystyle{ieeetr}
\bibliography{ref}
\endgroup

\end{document}